\documentclass{article} 
\usepackage{arxiv_conference,times}

\usepackage{amsmath,amsfonts,bm}

\def\eqref#1{equation~\ref{#1}}

\def\1{\bm{1}}

\DeclareMathAlphabet{\mathsfit}{\encodingdefault}{\sfdefault}{m}{sl}
\SetMathAlphabet{\mathsfit}{bold}{\encodingdefault}{\sfdefault}{bx}{n}

\usepackage{hyperref}
\usepackage{url}
\usepackage{graphicx,wrapfig}
\usepackage{enumitem}
\usepackage{booktabs}
\usepackage{amssymb}

\usepackage{booktabs}
\usepackage{graphicx}
\usepackage{caption}

\newtheorem{lemma}{Lemma} 

\title{The Canonical Subspace Hypothesis: A Persistent Low-Rank Geometry for LLM Generation}

\author{
    Firas Laakom\textsuperscript{1} \quad
    Haobo Chen\textsuperscript{2} \quad
    J\"{u}rgen Schmidhuber\textsuperscript{1} \quad
    Yuheng Bu\textsuperscript{2} 
    \\[0.5em]
    \textsuperscript{1} King Abdullah University of Science and Technology (KAUST), Thuwal, Saudi Arabia \\
    \textsuperscript{2} University of California, Santa Barbara, CA, USA
}

\usepackage[ruled,vlined]{algorithm2e}
\iclrfinalcopy 
\begin{document}

\maketitle

\begin{abstract}
Large language models predict the next token from vocabularies exceeding \(10^5\) tokens, suggesting an extremely high-dimensional output space. Yet it remains unclear whether their predictive distributions exploit this enormous space, or instead vary within a much smaller structure as context varies. We develop a spectral framework that characterizes this geometry directly in probability space. By separating the model's predictive marginal from context-dependent probability variation, the framework decomposes LLM next-token prediction into orthogonal token-side canonical modes, revealing both the dimensionality and orientation of the predictive geometry. Surprisingly, we find that LLM prediction is organized around a much smaller canonical geometry despite their vast vocabulary. Across model families and context distributions, nearly all context-dependent predictive variation is captured by a small set of dominant token modes:  only \(9.7\%\)--\(24.0\%\) of the token-space dimensions account for \(99.9\%\) of this variation. 
More surprisingly, this geometry remains largely intact under downstream
adaptation. Fine-tuning changes the model's conditional predictions while largely preserving the concentration of the canonical spectrum and the dominant canonical token subspace, even across different downstream tasks. These observations motivate the \emph{Canonical Subspace Hypothesis}:
pretrained language models organize next-token prediction around a
low-dimensional canonical token geometry that downstream adaptation largely
reuses rather than reconstructs. More broadly, our framework provides a general
tool for studying how the geometry of LLM prediction is formed, preserved, and
transformed throughout training.
\end{abstract}

\section{Introduction}

The dimensional structure of a language model's predictions determines how its output distribution varies with context. Modern LLMs predict
over vocabularies containing tens or hundreds of thousands of tokens
\citep{grattafiori2024llama,bai2023qwen}, yet it remains unclear whether
their next-token distributions explore this enormous output space or vary within a much lower-dimensional structure. Prior work has studied the
expressive capacity of next-token prediction, including architectural
limitations imposed by the softmax output layer
\citep{yang2017breaking}, the capacity of transformers to realize
context-to-distribution mappings \citep{madden2024nexttoken}, and, more
recently, which target next-token distributions can be elicited from pretrained
language models \citep{wang2025distribution}. While these works characterize what distributions a model can represent or produce, they leave open the geometry of the distributions LLMs generate as context changes. Understanding
this geometry may also shed light on why substantial behavioral adaptation can
often be achieved through comparatively low-dimensional modifications
\citep{aghajanyan2021intrinsic,hu2021lora}.

Low-dimensional structure has been studied extensively in language models, but
primarily in spaces other than the predictive distribution itself. Fine-tuning
updates can occupy low-dimensional parameter subspaces
\citep{aghajanyan2021intrinsic,ruppik2026less}; analyses of hidden states have
identified structured and partially stable internal representations under
adaptation \citep{jain2024mechanistically,confavreux2026comparing}; and fast-weight programmers and linear Transformers use matrix-valued internal states that are dynamically modified through outer-product updates \citep{schlag2021linear,irie2021going,irie2022modern}. The finite-dimensional hidden representation also imposes rank constraints on pre-softmax logits~\citep{yang2017breaking,godey2026lost,godey2024small}.
More recently, low-rank structure has also been studied in logit
representations spanning histories and future continuations
\citep{golowich2026sequences}. These results characterize parameters, internal representations, or pre-softmax scores, but do not determine the geometry of the normalized probability distributions produced by the model.

An autoregressive language model maps each context \(h\) to a
next-token distribution
$p_\theta(\cdot\mid h)\in\Delta^{V-1}$.
As the context changes, these distributions vary in a
high-dimensional probability space. The central question we study is whether this variation spans a high-dimensional space or is concentrated along a much smaller set of recurring token-space directions. This question cannot be
answered directly from low-rank structure in logits as in existing work~\cite{golowich2026sequences}: the softmax
transformation is nonlinear, and variation in probability space is strongly
affected by the highly non-uniform marginal frequencies of different tokens.
A direct analysis therefore requires a representation defined at the level of
the predictive distributions themselves.

\begin{figure}[t]
    \centering
    \includegraphics[width=0.99\linewidth]{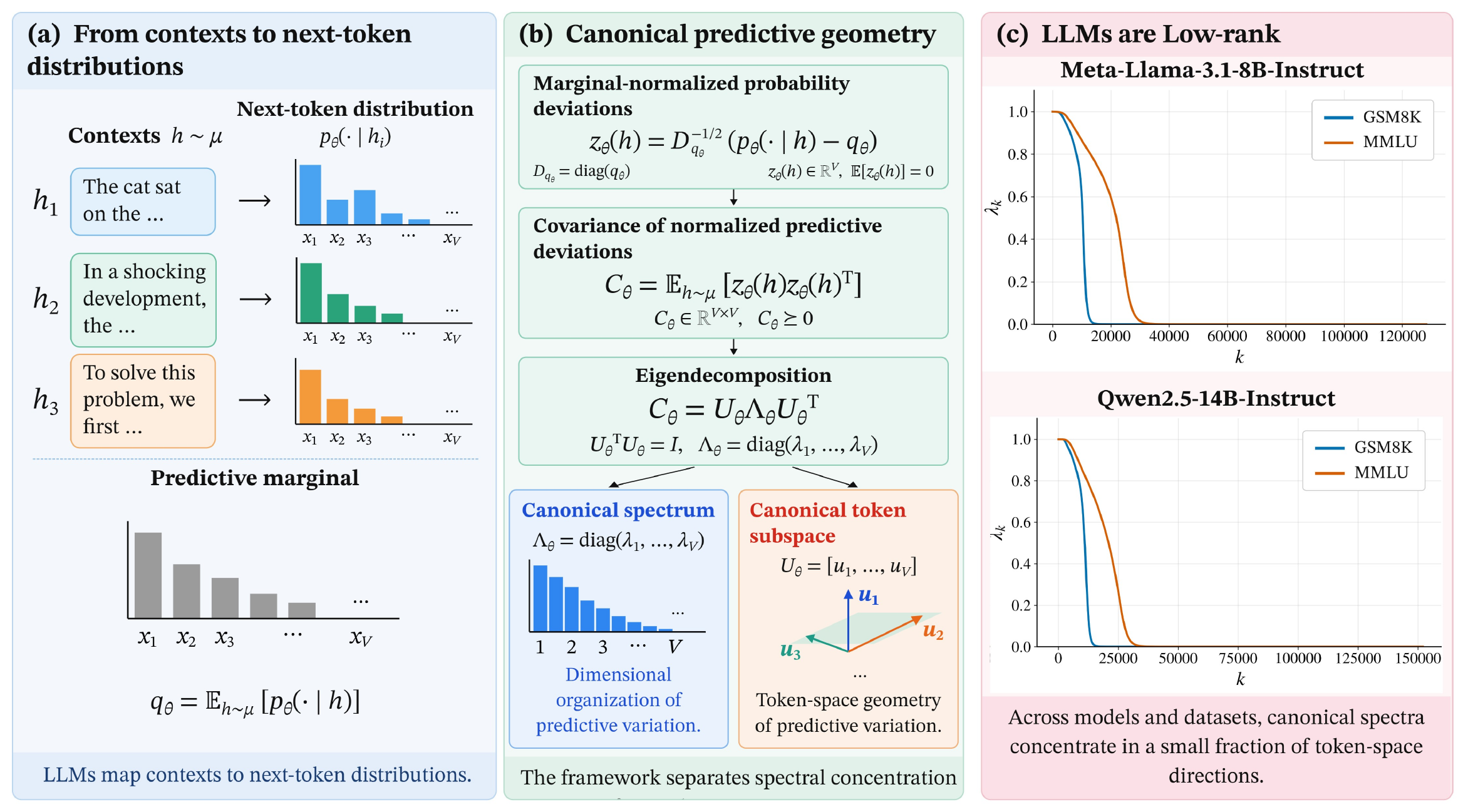}
    \caption{\textbf{Canonical geometry of LLM next-token prediction.}
    \textbf{(a)} An LLM maps each context \(h\) to a next-token distribution
    \(p_\theta(\cdot\mid h)\), whose average over contexts is the predictive
    marginal \(q_\theta\).
    \textbf{(b)} Our framework represents context-dependent predictive variation by
    the marginal-normalized deviations
    \(z_\theta(h)=D_{q_\theta}^{-1/2}(p_\theta(\cdot\mid h)-q_\theta)\) and
    eigendecomposes their covariance
    \(C_\theta=U_\theta\Lambda_\theta U_\theta^\top\), yielding both a canonical
    spectrum \(\Lambda_\theta\) and a canonical token subspace \(U_\theta\).
    \textbf{(c)} Applying this framework to LLMs reveals a strongly concentrated
    canonical spectrum: most context-dependent predictive variation lies in a small
    fraction of the available token-space directions.}
    \label{fig:llamaqwen-random-vs-pretrained-spectrum}
    \vspace{-1em}
\end{figure}

To address this, we develop a spectral framework to characterize the geometry of LLM next-token prediction. As illustrated in Figure \ref{fig:llamaqwen-random-vs-pretrained-spectrum}, we separate the model's context-independent predictive
marginal from its context-dependent predictive variation,
representing the resulting deviations in a marginal-normalized probability
space. This construction yields a token-side canonical operator whose
eigendecomposition identifies orthogonal directions of predictive variation.
Its eigenvalues quantify the strength of variation along each direction across contexts,
while its eigenvectors identify the corresponding token-space directions.
The framework therefore characterizes two complementary properties of prediction:
the \emph{dimensional organization} of predictive variation and the
\emph{geometry} of the directions that carry it. 

Our framework reveals a pronounced low-dimensional structure in LLMs' next-token distributions.
\textbf{Most context-dependent variation in LLM next-token distributions is
concentrated in a comparatively small set of dominant canonical token modes.}
Figure~\ref{fig:llamaqwen-random-vs-pretrained-spectrum} illustrates this
behavior for Meta-Llama-3.1-8B-Instruct and Qwen2.5-14B-Instruct. Although
their vocabularies contain \(128{,}256\) and \(152{,}064\) tokens,
respectively, the canonical spectra concentrate nearly all predictive
variation within a restricted portion of the available token space. The same
spectral concentration is observed when the geometry is estimated
independently from GSM8K and MMLU generations.


Beyond characterizing the dimensionality of next-token prediction, our
framework allows us to study how its geometry changes under downstream
adaptation. We surprisingly find that the low-dimensional spectral structure
of \(p_\theta(\cdot\mid h)\) is largely preserved during fine-tuning.
Furthermore, the dominant token-side subspace itself remains strongly aligned
with that of the foundation model, including across different downstream
tasks. These results suggest that fine-tuning largely reuses an existing
predictive geometry rather than constructing a new one. By explicitly identifying and tracking the dominant predictive subspace of
\(p_\theta(\cdot\mid h)\), our framework provides a concrete geometric view of
adaptation efficiency: substantial behavioral change can occur while reusing a
compact predictive structure already established by the foundation model.

These observations motivate the \textbf{Canonical Subspace Hypothesis}:
\emph{language-model pretraining\footnote{Throughout this paper, for brevity, we use \emph{pretrained model} to
refer to the released instruction-following foundation checkpoints used in our
experiments. These models undergo large-scale next-token pretraining followed by
instruction post-training.} organizes next-token prediction around a
low-dimensional token geometry that downstream adaptation largely reuses
rather than reconstructs}. This provides a predictive-space counterpart to
recent evidence that fine-tuning can elicit, reorganize, or amplify structure
already present in the base model
\citep{jain2024mechanistically,chen2026does,confavreux2026comparing}. 

Our contributions are threefold. First, we develop a spectral framework for
characterizing LLM prediction directly in probability space, separating the
strength of context-dependent predictive variation from the geometry of the
token directions that carry it.  Second, using
this framework, we uncover a pronounced low-dimensional predictive geometry
across model families and context distributions. Third, we study downstream fine-tuning with our framework and find that it largely preserves both the concentration of the canonical spectrum and the dominant canonical token subspace. Together, these
results indicate that the ambient dimensionality of the vocabulary
substantially overstates the dimensionality of the predictive variation used
by an LLM.

\section{Canonical Geometry of Next-Token Prediction}
\label{sec:canonical_geometry}

\subsection{Canonical Decomposition and Predictive Dependence}
\label{sec:canonical_modes}
\label{sec:context_token_dependence}

An autoregressive language model assigns a next-token distribution \(p_\theta(x\mid h)\) to each context \(h=x_{<t}\), with \(x\in\mathcal V\) and alphabet size \(|\mathcal V|=V\). For a context distribution \(H\sim\mu\), this conditional distribution admits the following canonical decomposition \citep{huang2024universal}
\begin{equation}
p_\theta(x\mid h)
= q_\theta(x)\left[1+\sum_{k=1}^{V-1}\sigma_k^{(\theta)}
\phi_k^{(\theta)}(h)\psi_k^{(\theta)}(x)\right],
\label{eq:modal_decomposition}
\end{equation}
where \(q_\theta(x)=\mathbb E_{H\sim\mu}[p_\theta(x\mid H)]\) is the model's next-token marginal distribution induced over $\mu$. The dependence on \(\mu\) is suppressed in the notation.

The decomposition separates the context-independent marginal distribution \(q_\theta\) from the ways context redistributes probability across tokens. The token-side canonical mode \(\psi_k^{(\theta)}\) and  the context-side canonical mode \(\phi_k^{(\theta)}(h)\) are the paired singular functions of the ratio \(p_\theta(x\mid h)/q_\theta(x)-1\). Specifically, for the \(k\leq V-1\) nonzero modes, they have zero mean and satisfy
\begin{equation}
\begin{aligned}
\mathbb E_{q_\theta}[\psi_k^{(\theta)}(X)]&=0,
&\mathbb E_{\mu}[\phi_k^{(\theta)}(H)]&=0,\\
\mathbb E_{q_\theta}[\psi_k^{(\theta)}(X)\psi_\ell^{(\theta)}(X)]&=\delta_{k\ell},
&\mathbb E_{\mu}[\phi_k^{(\theta)}(H)\phi_\ell^{(\theta)}(H)]&=\delta_{k\ell}.
\end{aligned}
\label{eq:canonical_functions}
\end{equation}
Thus, the modes capture orthogonal components of the next-token prediction distribution, forming the basis of an orthogonal subspace. The singular value \(\sigma_k^{(\theta)}\) quantifies the strength of the corresponding context-token dependence. Under the joint distribution induced by \(H\sim\mu\) and \(X\mid H\sim p_\theta(\cdot\mid H)\), it has been shown in~\citep{huang2024universal},
\begin{equation}
\mathbb E[\phi_k^{(\theta)}(H)\psi_\ell^{(\theta)}(X)]
=\sigma_k^{(\theta)}\delta_{k\ell},
\qquad 1\geq\sigma_1^{(\theta)}\geq\cdots\geq\sigma_r^{(\theta)}>0.
\label{eq:singular_values}
\end{equation}
Therefore, the singular values are correlations between paired context and token features. Individual modes are defined up to paired sign changes and rotations within repeated singular values.

We call their ordered squares the \emph{canonical predictive spectrum}, padding with zeros when needed:
\begin{equation}
\lambda_k^{(\theta)}=(\sigma_k^{(\theta)})^2,
\qquad 1 \geq\lambda_1^{(\theta)}\geq\lambda_2^{(\theta)}\geq\cdots\geq0.
\label{eq:canonical_spectrum}
\end{equation}

\paragraph{Why probability-space geometry is distinct from logit rank.}
For a standard language-model head,
\(
\ell_\theta(\cdot,h)=W r_\theta(h)+b
\),
so a matrix of logits across contexts has rank at most \(d+1\), where \(d\)
is the hidden dimension. Our canonical spectrum does not have this architectural
rank constraint. It is defined from the realized conditional probabilities
after the nonlinear softmax transformation and after removing and normalizing
by the predictive marginal \(q_\theta\). 
A low-dimensional logit parameterization can therefore trace a nonlinear manifold in probability space whose covariance matrix has substantially higher rank.
Appendix~\ref{app:logit_rank} further explains this distinction.

\paragraph{Information-theoretic interpretation.}
Let \(P_\theta(h,x)=\mu(h)p_\theta(x\mid h)\). To help us further interpret this canonical predictive spectrum, we provide the following lemma, which directly connects the spectrum to information measures.

\begin{lemma}(Canonical spectrum and predictive dependence)
The \(\chi^2\)-information between context and the model-predicted next token induced by $P_\theta(h,x)$ satisfies
\begin{equation}
\chi^2(P_\theta(h,x)\|\mu(h) q_\theta(x))
\triangleq \mathbb E_{H\sim\mu}\!\left[\sum_x
\frac{(p_\theta(x\mid H)-q_\theta(x))^2}{q_\theta(x)}\right]
=\sum_{k=1}^{V-1}\lambda_k^{(\theta)}.
\label{eq:chi_square_spectrum}
\end{equation}
\end{lemma}

\paragraph{Remark (Connection to mutual information).}
Shannon mutual information, which is defined as
$I_\theta(H;X)\triangleq \mathbb E_{P_\theta}\!\left[\log \frac{p_\theta(X\mid H)}{q_\theta(X)}\right]$,
also measures context-token dependence. When this dependence is weak, mutual information is approximately one-half of the $\chi^2$-information, using natural logarithms. This approximation follows from a second-order Taylor expansion of $(1+t)\log(1+t)$ around zero.


The spectrum describes how context--token dependence is distributed across orthogonal modes: its sum equals the $\chi^2$-information, while its concentration indicates how few modes carry most of that dependence. All eigenvalues vanish if and only if the next-token is independent of context.

\subsection{Estimating the Spectrum from a Finite Dataset}
\label{sec:practical_estimation}

\paragraph{Gram matrix and eigendecomposition.}
The population spectrum above is defined jointly by the model and a context distribution \(\mu\). It can be recovered through an eigendecomposition of the Gram matrix. To see this, define the whitened probability-deviation vector and its Gram operator
\begin{equation}
z_\theta(h)
=
D_{q_\theta}^{-1/2}
\left(
p_\theta(\cdot\mid h)-q_\theta
\right)
\in
\mathbb{R}^{V}, \qquad
C_\theta
=
\mathbb{E}_{h\sim\mu}
\left[
z_\theta(h)
z_\theta(h)^\top
\right].
\end{equation}
where \(D_{q_\theta}=\operatorname{diag}(q_\theta)\). The eigendecomposition
\(C_\theta=U_\theta\Lambda_\theta U_\theta^\top\)
recovers the canonical predictive spectrum, with eigenvalues
\(\lambda_k^{(\theta)}=(\sigma_k^{(\theta)})^2\).
The corresponding eigenvectors give the token-side canonical modes in normalized coordinates:
\(u_k^{(\theta)}(x)=\sqrt{q_\theta(x)}\,\psi_k^{(\theta)}(x)\).
Thus, this eigendecomposition provides both spectrum and token-side modes without computing the context-side vectors returned by a full SVD, which is extremely costly when the number of contexts is large.

\paragraph{Empirical plug-in estimation.}
In practice, we estimate these quantities from a fixed finite dataset of contexts \(\mathcal D=\{h_i\}_{i=1}^N\), using its empirical distribution and corresponding predictive marginal:
\begin{equation}
\widehat\mu_{\mathcal D}=\frac1N\sum_{i=1}^N\delta_{h_i},
\qquad
\widehat q_\theta(x)=\frac1N\sum_{i=1}^N p_\theta(x\mid h_i).
\label{eq:empirical_marginal}
\end{equation}
Here \(\delta_{h_i}\) denotes a point mass at context \(h_i\). The marginal \(\widehat q_\theta\) averages model probabilities, not observed next-token counts. The empirical canonical spectrum is the exact spectrum of the joint law \(\widehat\mu_{\mathcal D}(h)p_\theta(x\mid h)\). It is a plug-in estimate of the population spectrum when the dataset represents the intended context distribution. Replacing the population marginal and expectation in the Gram operator by their empirical counterparts gives
\begin{equation}
\widehat z_i=D_{\widehat q_\theta}^{-1/2}
\bigl(p_\theta(\cdot\mid h_i)-\widehat q_\theta\bigr),
\qquad
\widehat C_\theta=\frac1N\sum_{i=1}^N\widehat z_i\widehat z_i^\top,
\label{eq:empirical_gram}
\end{equation}
where \(D_{\widehat q_\theta}=\operatorname{diag}(\widehat q_\theta)\), restricted to positive-marginal tokens.
The matrix with columns \(\widehat z_i/\sqrt N\) has size \(V\times N\), with $N > V$.  The full algorithm is presented in Algorithm~\ref{alg:canonical_geometry}
\begin{equation}
\widehat C_\theta=\widehat U_\theta\widehat\Lambda_\theta\widehat U_\theta^\top,
\qquad
\widehat\Lambda_\theta=\operatorname{diag}(\widehat\lambda_1^{(\theta)},\ldots).
\label{eq:empirical_eigendecomposition}
\end{equation}
The eigenvalues are the squared singular values, and the columns of \(\widehat U_\theta\) are the token directions in normalized coordinates; the corresponding canonical functions are \(\widehat\psi_k(x)=\widehat u_k(x)/\sqrt{\widehat q_\theta(x)}\).

\begin{algorithm}[t]
\caption{Canonical Predictive Geometry}
\label{alg:canonical_geometry}
\KwIn{Next-token distributions $\{p_i=p_\theta(\cdot\mid h_i)\}_{i=1}^{N}$}
\KwOut{Canonical spectrum $\widehat{\Lambda}_\theta$ and token directions $\widehat{U}_\theta$}

$\widehat q_\theta \gets \frac{1}{N}\sum_{i=1}^{N} p_i$\;

$\widehat C_\theta \gets 0_{V\times V}$\;

\For{$i=1,\ldots,N$}{
    $\widehat z_i \gets
    D_{\widehat q_\theta}^{-1/2}
    (p_i-\widehat q_\theta)$\;

    $\widehat C_\theta \gets
    \widehat C_\theta +
    \frac{1}{N}\widehat z_i\widehat z_i^\top$\;
}

$(\widehat U_\theta,\widehat\Lambda_\theta)
\gets \operatorname{Eigendecom}(\widehat C_\theta)$\;
\end{algorithm}

\paragraph{Estimation details.}
The estimated geometry depends on both the model and the distribution of
generated contexts. For a fixed dataset, each model generates its own
autoregressive trajectories and therefore induces its own empirical context
distribution and predictive marginal \(\widehat q_\theta\). Consequently,
both the canonical eigenvalues and token directions can vary with the model
and the probing dataset. 

We estimate each geometry from \(N=10^6\) generated contexts.
Despite eliminating the context dimension before eigendecomposition,
Algorithm~\ref{alg:canonical_geometry} still requires decomposing a \(V \times V\) token-side covariance matrix, with \(O(V^2)\) memory complexity. For modern LLM vocabularies, this matrix can be enormous
(e.g., \(150k \times 150k\)), making standard single-node dense eigendecomposition computationally impractical.
To overcome this challenge, we develop a distributed algorithm that computes the full symmetric eigendecomposition in double precision using ScaLAPACK \texttt{PDSYEVD}. The covariance matrix is distributed across MPI processes using a two-dimensional block-cyclic layout.

\section{Foundation LLMs Exhibit a Low-Dimensional Predictive Geometry}
\label{sec:predictive_geometry}

The proposed framework in Section~\ref{sec:canonical_geometry} turns the dimensionality of next-token prediction of LLMs into a
spectral analysis problem, allowing us to study the question: \emph{how many directions in token space does an LLM actually use as its predictions change with context?} A priori, there is little reason to expect the answer to be small. Modern language models \citep{liu2024deepseek,touvron2023llama,bai2023qwen} predict over vocabularies containing tens or even hundreds of thousands of tokens, and context could in principle reshape the next-token distribution along a correspondingly large collection of independent directions. In the canonical spectrum, this would appear as substantial eigenvalues extending throughout a broad portion of the available token space.

\subsection{Experimental Setup}
\label{sec:experimental_setup}

\paragraph{Models and datasets.}
We study Meta-Llama-3.1-8B-Instruct and Qwen2.5-14B-Instruct, whose large
vocabularies provide high-dimensional ambient token spaces in which to study
predictive geometry. Our main spectral analysis uses GSM8K and MMLU, providing
two substantially different distributions of problems and generated reasoning
trajectories. We additionally use ELI5 and GSM8K in the post-training
experiments described later in this section. 

\paragraph{Sampling predictive contexts.}
For each model--dataset configuration, we construct the context distribution
through autoregressive generation. Given a dataset example \(x\), we append
the instruction \emph{``think step by step''} and let the model generate up to 512 tokens. Throughout our experiments, we generate trajectories using deterministic greedy decoding (\(\tau=0\)), without top-\(p\) or top-\(k\) truncation.

At generation step \(t\), the
context
\[
h_t = (x,\text{``think step by step''},x_1,\ldots,x_{t-1})
\]
contains both the original input and the model's previously generated tokens. We
evaluate and store the model's full next-token probability distribution $p_\theta(\cdot\mid h_t)\in\mathbb{R}^{V} $ before generating the next token. We then append the generated token to the context and repeat this process. After completing each trajectory, we move to the next dataset example until we collect \(N=10^6\)
next-token contexts.

Importantly, the resulting context distributions are model-dependent. Although models are
evaluated using the same dataset and prompting protocol, their generated
trajectories may differ, and therefore each model induces its own empirical distribution over contexts.

\paragraph{Estimating the canonical geometry.}
From the resulting \(10^6\) next-token distributions, we estimate the
model-specific predictive marginal $\widehat q_\theta$,
construct the whitened probability deviations
$\widehat z_i$ and form $
\widehat C_\theta$. Then,
we eigendecompose \(\widehat C_\theta\) as described in
Section~\ref{sec:practical_estimation}. Its ordered eigenvalues define the
canonical predictive spectrum, while the corresponding eigenvectors define
the token-side predictive geometry used in the subspace analyses below.

\subsection{Next-Token Prediction Is Low-Dimensional}
\label{sec:pretraining_low_rank}

We first ask how many token-space directions carry substantial
context-dependent predictive variation in a foundation LLM. If next-token prediction uses a large portion of the available vocabulary space, appreciable
eigenvalues would span a large fraction of the \(V\) canonical
directions. Conversely, concentration of spectral energy in the leading modes indicates a low-rank predictive geometry.

We estimate the canonical spectrum independently for
Meta-Llama-3.1-8B-Instruct  and Qwen2.5-14B-Instruct \citep{qwen2.5,qwen2} using the GSM8K \citep{cobbe2021gsm8k} and MMLU \citep{hendryckstest2021}
generation distributions described in Section~\ref{sec:experimental_setup}.
For each model--dataset pair, the geometry is estimated from \(10^6\)
autoregressive contexts. Figure~\ref{fig:llamaqwen-random-vs-pretrained-spectrum}
shows the resulting ordered eigenvalues. Across both models and datasets, the
spectrum is strongly concentrated: the leading canonical modes carry most of
the context-dependent predictive variation, followed by a broad spectral tail
with negligible eigenvalues.

\begin{figure*}[t]
\centering

\begin{minipage}[c]{0.4\textwidth}
\centering

\vspace{0.2cm} 

\captionof{table}{\textbf{Effective dimension of next-token prediction.}
\(r_{0.999}\) denotes the smallest number of canonical modes accounting for
\(99.9\%\) of the total spectral energy. Additional threshold analyses are presented in Appendix \ref{threshold_dimension}}
\label{tab:effective_dimension}

\vspace{0.4em}

\resizebox{\linewidth}{!}{%
\begin{tabular}{llrr}
\toprule
Model & Dataset & \(r_{0.999}\) & \(r_{0.999}/V\) \\
\midrule
Llama-3.1 & GSM8K & 13,476 & 10.51\% \\
Llama-3.1 & MMLU  & 30,787 & 24.00\% \\
Qwen2.5  & GSM8K & 14,716 &  9.68\% \\
Qwen2.5  & MMLU  & 32,142 & 21.14\% \\
\bottomrule
\end{tabular}
}
\end{minipage}
\hfill
\begin{minipage}[c]{0.59\textwidth}
\centering

\includegraphics[width=0.5\linewidth]{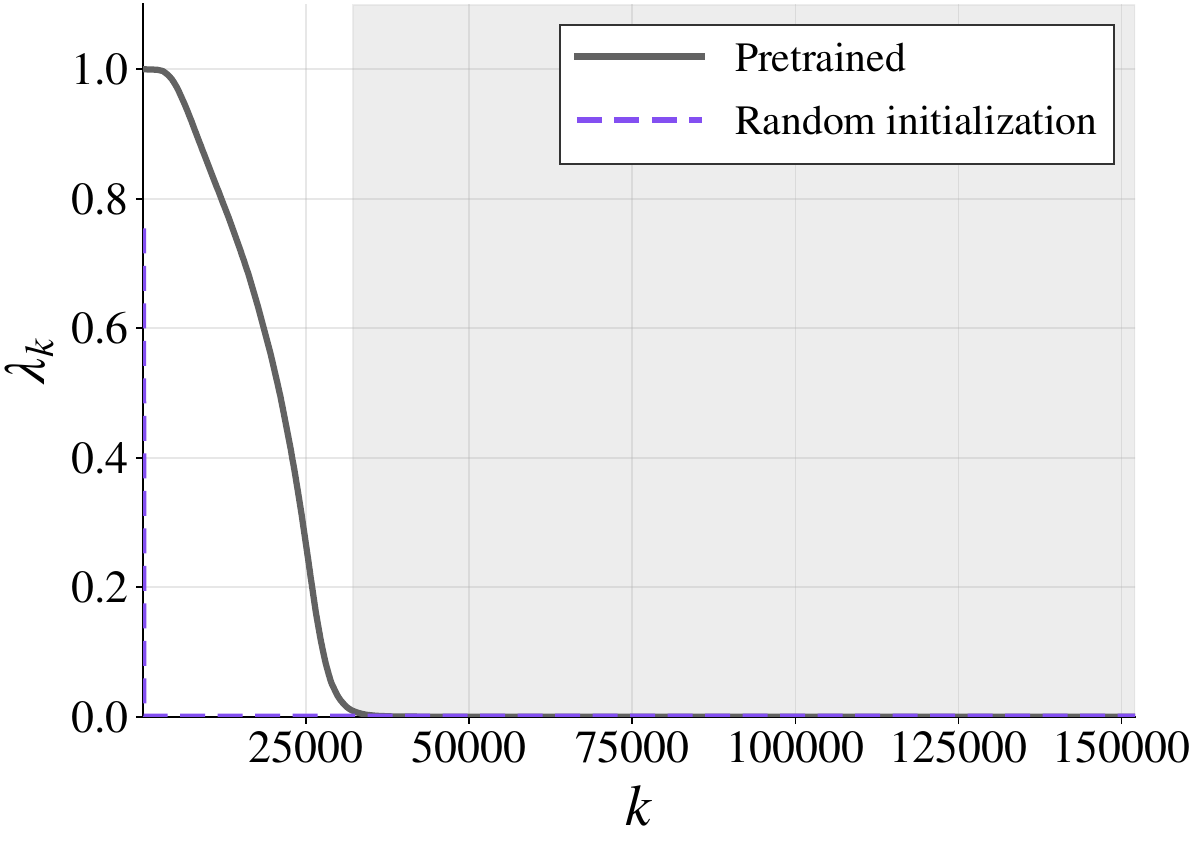}
\includegraphics[width=0.49\linewidth]{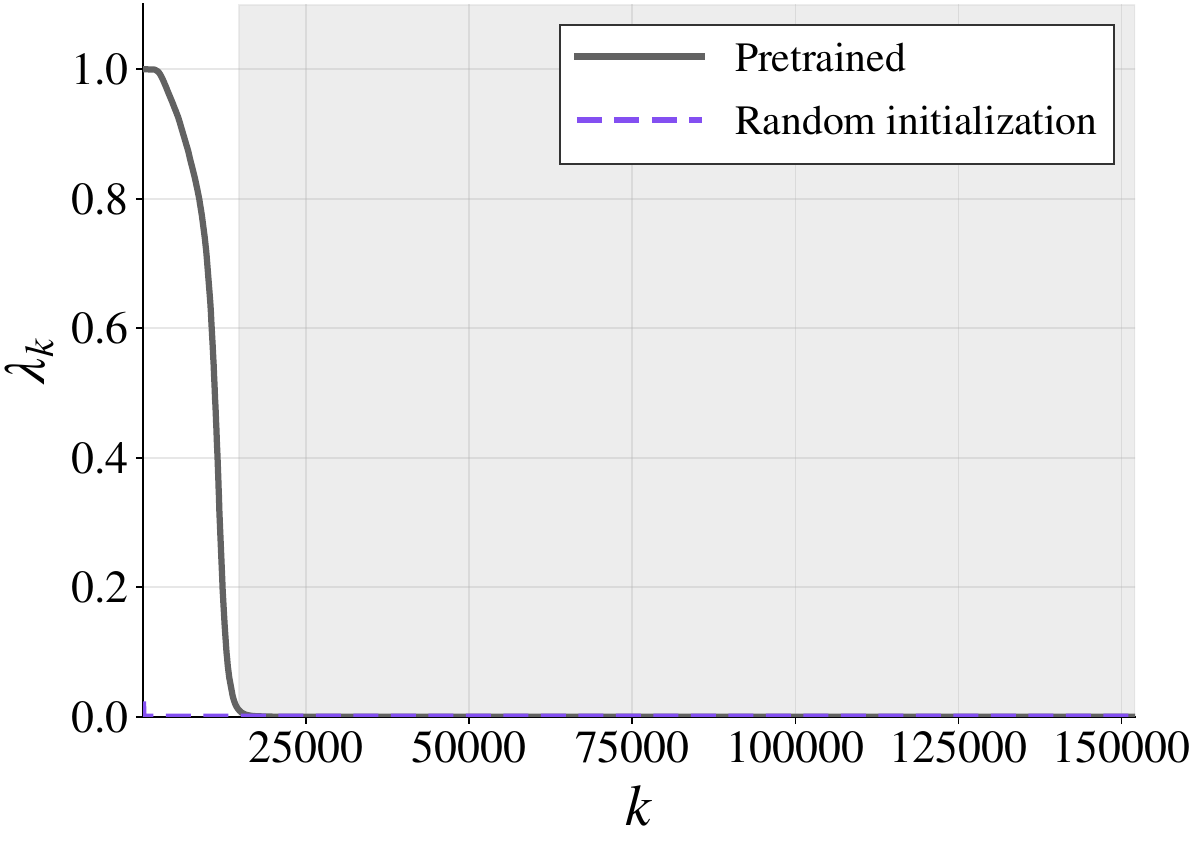}

\captionof{figure}{\textbf{Training induces a structured predictive spectrum.}
Ordered canonical eigenvalues for Qwen2.5-14B-Instruct on MMLU (left) and  GSM8K (right).
Solid curves denote foundation models and dashed curves denote randomly initialized
models with the same architecture. The shaded region denotes the spectral tail beyond \(r_{0.999}\).}
\label{fig:pretrained_vs_random}

\end{minipage}

\end{figure*}

\paragraph{Effective predictive dimension.}
To quantify this concentration, we define the cumulative predictive energy
\[
\mathcal{E}_\theta(r)
=
\frac{\sum_{k=1}^{r}\widehat{\lambda}_k^{(\theta)}}
     {\sum_{k=1}^{V}\widehat{\lambda}_k^{(\theta)}},
\]
and the effective dimension at level \(\alpha\),
\[
r_\alpha
=
\min\{r:\mathcal{E}_\theta(r)\geq\alpha\}.
\]
We use \(r_{0.999}\) to denote the number of canonical modes required
to capture \(99.9\%\) of the total context-dependent predictive variation.
Table~\ref{tab:effective_dimension} quantifies the spectral concentration
shown in Figure~\ref{fig:llamaqwen-random-vs-pretrained-spectrum}.
On GSM8K, only 13,476 modes for Llama and 14,716 modes for Qwen
are needed to capture \(99.9\%\) of predictive variation, representing
just 10.51\% and 9.68\% of their respective vocabulary dimensions.
On MMLU, the effective dimensions are higher, requiring 30,787 modes
for Llama and 32,142 for Qwen, or 24.00\% and 21.14\% of their
vocabulary dimensions, respectively.
Across both models and datasets, even at the stringent \(99.9\%\)
threshold, most token-space directions contribute negligibly to
context-dependent predictive variation.

The effective dimension depends on the context distribution: MMLU consistently requires a larger fraction of token space than GSM8K for both model families. This suggests that different tasks induce different levels of complexity in next-token prediction, with MMLU exhibiting more diversity in context-dependent predictive variation. Nevertheless, despite these differences in effective dimension, both model families exhibit strong spectral concentration across datasets. This suggests that the low-dimensional organization of next-token prediction is a consistent property across the models and context distributions studied, rather than a phenomenon specific to a particular task.

\vspace{-0.5em}
\subsection{The Low-Dimensional Geometry Is Learned}
\label{sec:random_control}
\vspace{-0.5em}
The preceding result establishes that foundation LLMs exhibit a low-dimensional predictive geometry, but leaves open how this structure emerges. In
particular, language-model logits are already subject to dimensional
constraints induced by the hidden representation and linear output map
\citep{godey2026lost,godey2024small}. We therefore ask
whether the observed canonical structure is simply an architectural
consequence or instead emerges through large-scale pre-training. \\
To isolate this effect with our framework, we compare each foundation model with a randomly
initialized model having the same architecture, tokenizer, vocabulary, and
output parameterization. Random and trained models are evaluated on the same
dataset and with the same autoregressive generation protocol. Figure~\ref{fig:pretrained_vs_random} and results in Appendix~\ref{random_pretrained_appendix} show that the two regimes are
qualitatively different. Randomly initialized models exhibit little
context-dependent predictive structure beyond a small number of leading
components. Importantly, the nearly degenerate spectrum of the randomly initialized model, where almost all eigenvalues carry negligible energy, should not be interpreted as evidence that it possesses an even stronger low-dimensional predictive representation. Rather, it reflects the near absence of structured context-dependent prediction. Pretraining activates a much broader set of nontrivial canonical modes; the notable result is that this learned predictive variation nevertheless remains concentrated within a restricted fraction of the available token space. Appendix~\ref{app:predictive_marginal} shows that token-frequency statistics may contribute to the observed spectral concentration, but do not determine it: the ranked predictive marginal and canonical spectrum exhibit qualitatively different behavior across random initialization, pretraining, and fine-tuning.

The observed low-dimensional geometry is therefore not explained by the
architecture alone. Pre-training creates substantial context-dependent predictive
variation while organizing that variation within a limited set of token-side
directions. This is distinct from the usual low-rank constraint on logits:
our spectrum is computed from the model's realized next-token probability
distributions after the nonlinear softmax transformation and relative to the
model-induced predictive marginal.

\vspace{-1em}
\subsection{Fine-Tuning Preserves the Dominant Predictive Subspace}
\label{sec:finetuning_geometry}
\vspace{-0.2cm}

Beyond characterizing the predictive geometry of pre-trained foundation LLMs, our
framework can be used to study how this geometry changes under downstream adaptation. In this subsection, we ask two questions: does fine-tuning preserve the
low-dimensional organization of predictive variation, and, more strongly,
does it preserve the dominant token-space directions themselves? We fine-tune
Qwen2.5-14B-Instruct independently on GSM8K and ELI5 and re-estimate its
canonical geometry before and after adaptation. Each geometry is estimated
from \(10^6\) autoregressive contexts generated using the protocol in
Section~\ref{sec:experimental_setup}. Because generation is model-dependent, the resulting empirical context distribution can differ before and after fine-tuning.

\vspace{-0.4cm}
\paragraph{Fine-tuning setup.}
We fine-tune Qwen2.5-14B-Instruct separately on GSM8K and ELI5 using
LoRA-based supervised fine-tuning. LoRA adapters are applied to all attention
and MLP projection layers with rank \(64\) and scaling factor \(128\). Both
models are trained for 100 optimization steps with learning rate
\(5\times10^{-6}\), effective batch size \(16\), and maximum sequence length
\(16{,}000\); all reported spectral analyses use the checkpoint at step 100.
For GSM8K, we train on the official training split using the original
step-by-step rationales as targets, with final answers formatted using
\verb|\boxed{}|. For ELI5, we use the
\texttt{sentence-transformers/eli5} question--answer pairs, with a 90/10
train--validation split (seed 42), and train on the provided long-form answers.

\vspace{-1em}
\paragraph{Does fine-tuning preserve the low-dimensional spectrum?}
We first compare the canonical eigenvalue spectra before and after fine-tuning.
If adaptation introduces substantially new predictive directions, spectral
energy should spread into modes that were weak in the foundation model.

\begin{figure}[t]
\centering
\includegraphics[width=0.49\linewidth]{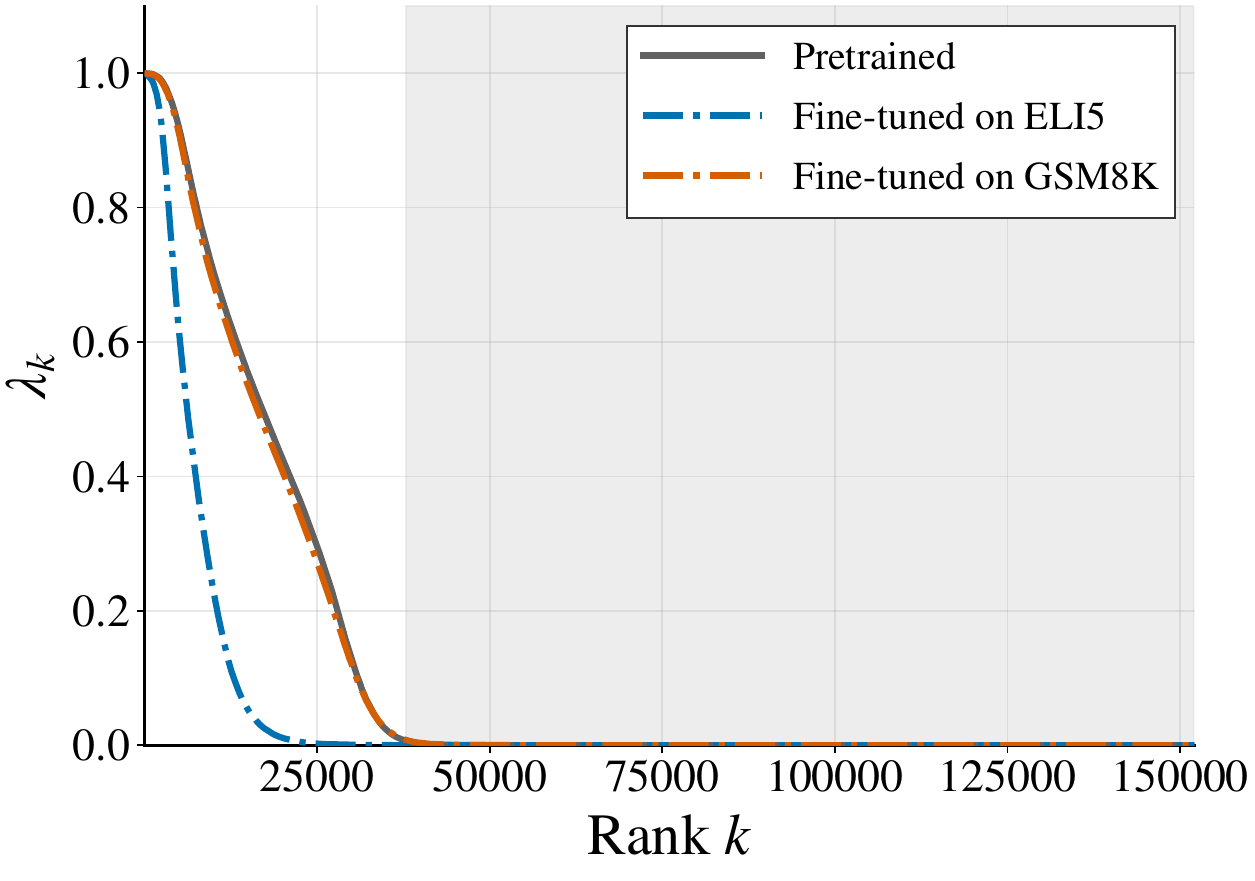}
\includegraphics[width=0.49\linewidth]{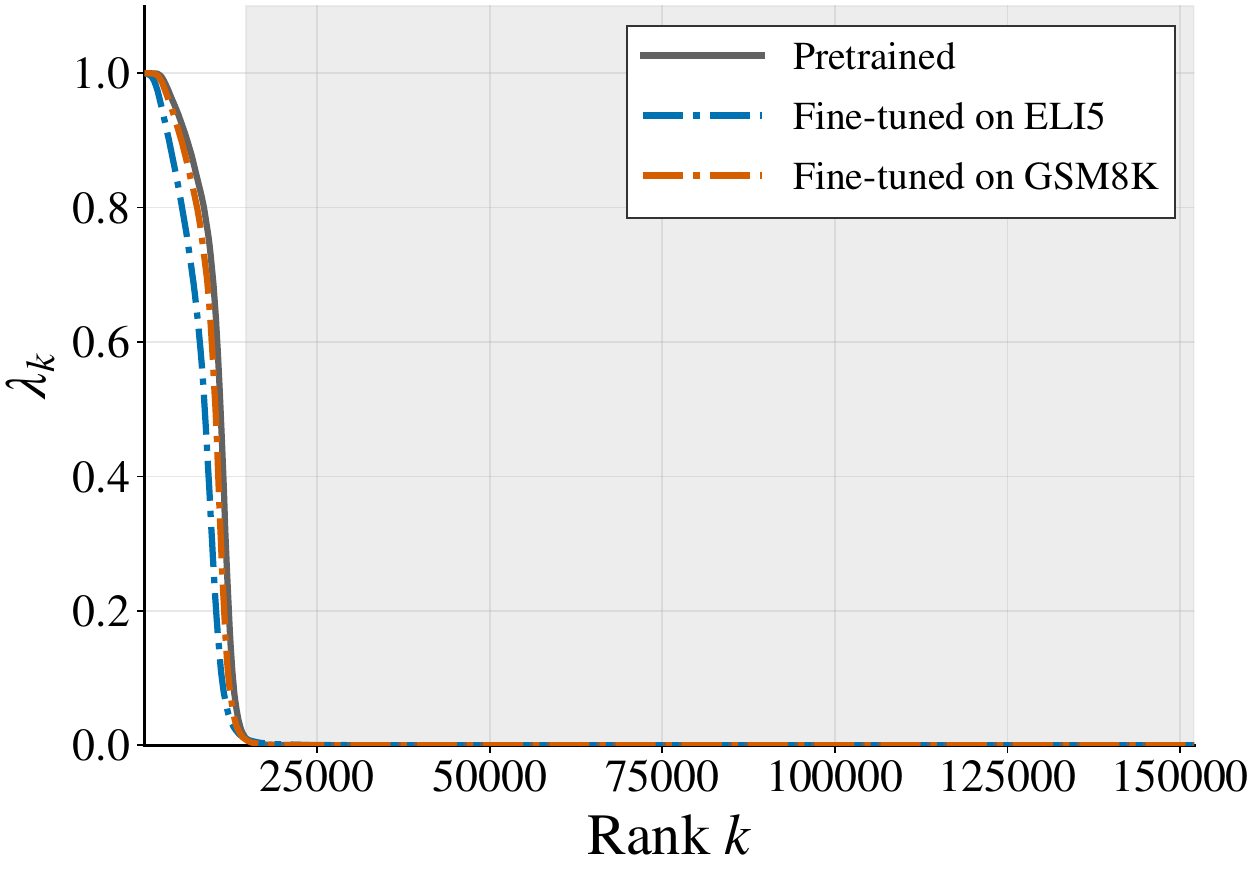}
\caption{\textbf{Fine-tuning preserves the low-dimensional canonical spectrum.}
Canonical eigenvalue spectra of Qwen2.5-14B-Instruct before and after fine-tuning, estimated using generations from ELI5 (left) and GSM8K (right). The shaded region starts at the minimum rank required to capture \(99.9\%\) of the foundation model's total spectral energy.}
\vspace{-1em}
\label{fig:finetuning_spectrum}
\end{figure}

Figure~\ref{fig:finetuning_spectrum} shows that fine-tuning changes the
magnitudes of individual modes but leaves the overall spectral concentration
largely unchanged. In both evaluation distributions, most predictive variation
remains concentrated in the same restricted range of leading modes. Fine-tuning therefore preserves the low-dimensional organization of next-token prediction. More interestingly, the fine-tuned spectra decay slightly earlier, suggesting that supervised fine-tuning further concentrates predictive variation rather than expanding it into previously inactive directions. Thus, adaptation appears to specialize the model largely within the predictive geometry already established by the foundation model, while suppressing some of its weaker modes.

\vspace{-1em}
\paragraph{Does fine-tuning preserve the same canonical token subspace?}
Similar spectra do not imply similar geometry: two models can concentrate
predictive variation in the same number of dimensions while using different
token-space directions. We therefore compare the leading canonical subspaces
directly.  For a probing dataset \(D\), let \(U_{\mathrm{base},r}^{D}\) denote the leading
\(r\) canonical directions of the foundation model, and let
\(U_{\mathrm{ft},r}^{D}\) denote the corresponding directions after
fine-tuning. Each model's canonical operator is constructed using its own
predictive marginal \(\widehat q_\theta\), as defined in Section~\ref{sec:practical_estimation}. Because
all comparisons use the same tokenizer and vocabulary, the resulting
eigenvectors share the same token-index coordinate system. The comparison
therefore measures alignment between the models' marginal-normalized canonical
predictive subspaces. We quantify this alignment using
\begin{equation}
\operatorname{Overlap}_r(U_A,U_B)
=
\frac{1}{r}
\left\|
U_A^\top U_B
\right\|_F^2.
\label{eq:subspace_overlap}
\end{equation}
This quantity equals one when the two subspaces coincide and zero when they are
orthogonal. For independent isotropic \(r\)-dimensional subspaces in
\(\mathbb{R}^{V}\), its expected value is \(r/V\).

\begin{figure}[t]
\centering
\includegraphics[width=0.45\linewidth]{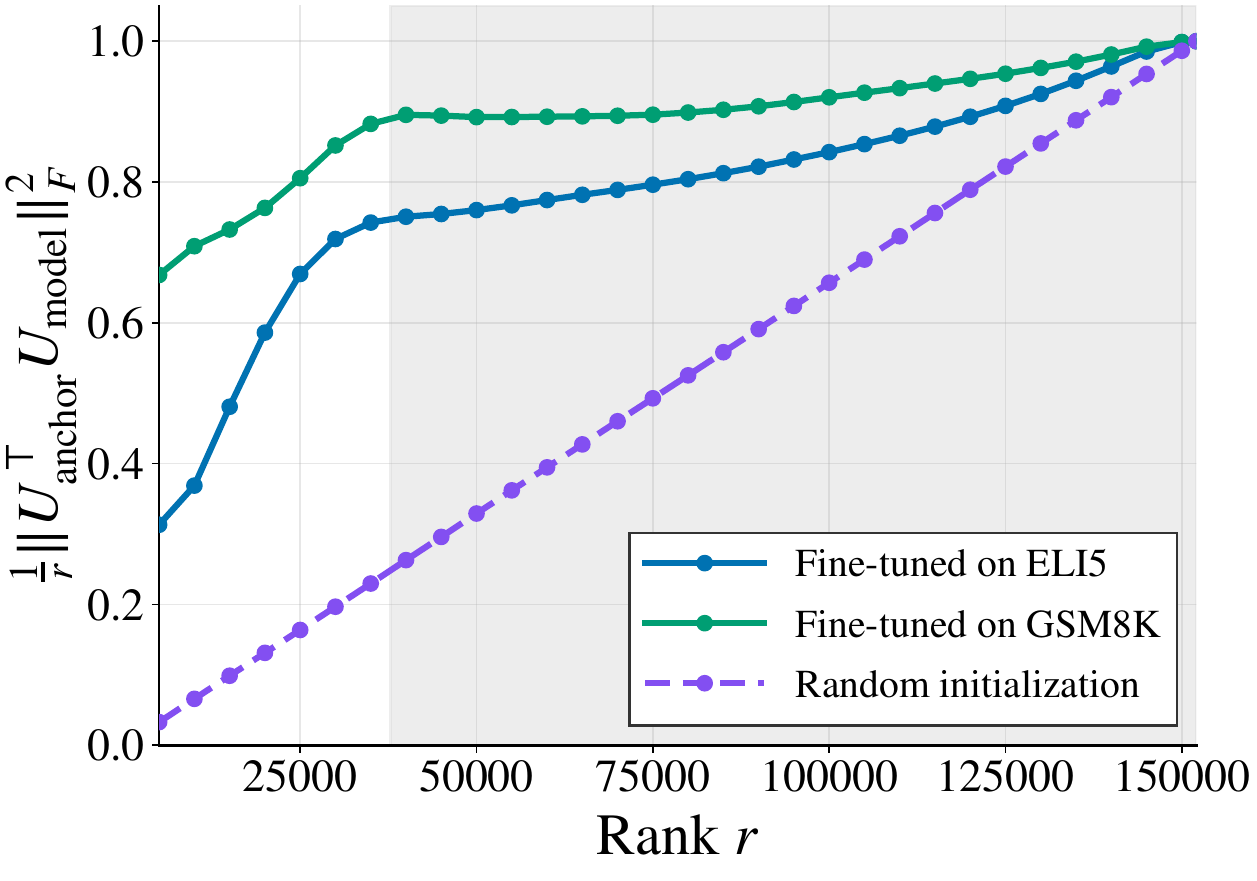}
\includegraphics[width=0.45\linewidth]{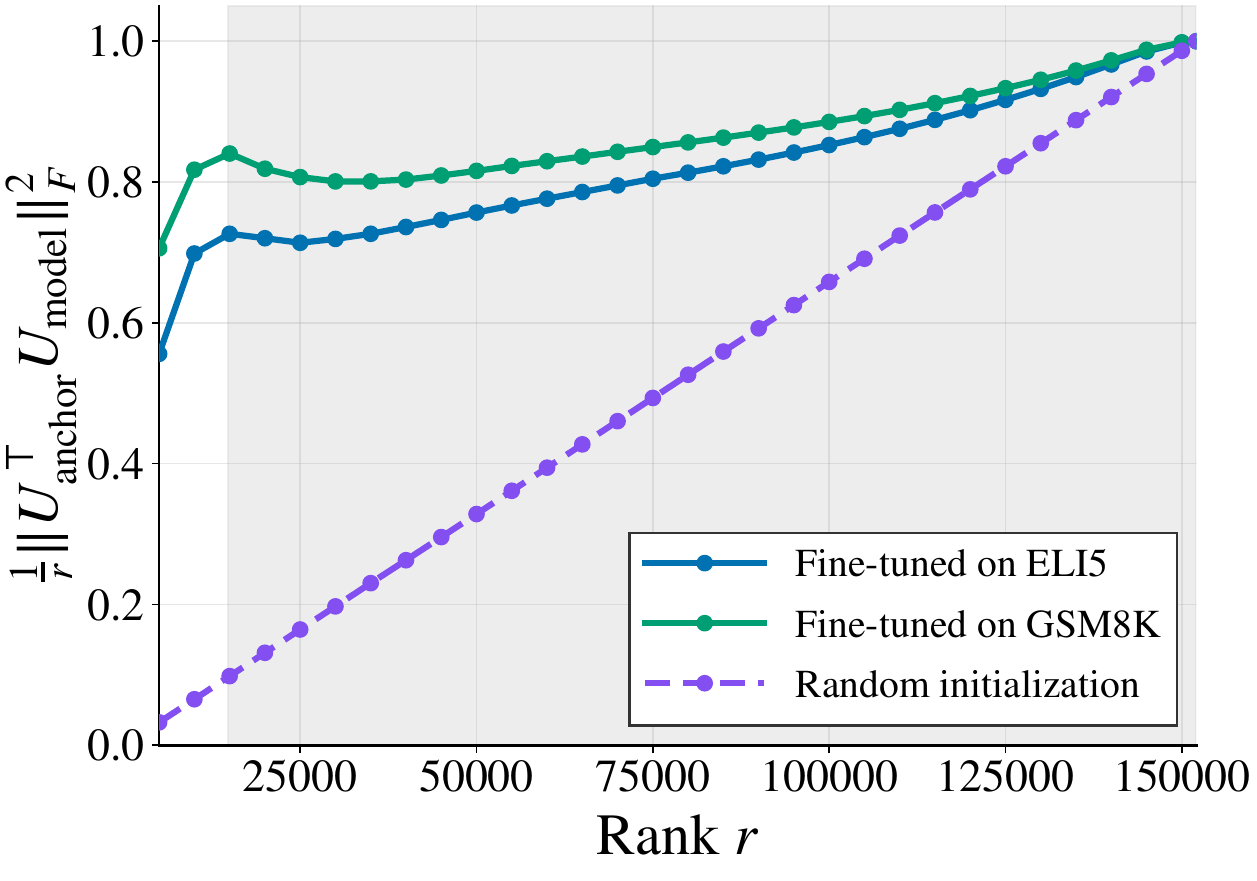}
\caption{\textbf{Fine-tuning preserves much of the dominant token subspace.}
Overlap with the LLM canonical subspace estimated on ELI5
(left) and GSM8K (right). Curves compare the anchor with models fine-tuned
on ELI5 and GSM8K and with a randomly initialized model. The shaded region
begins at the rank containing \(99.9\%\) of the foundation model's cumulative
spectral energy.}
\label{fig:finetuning_overlap}
\vspace{-0.3cm}
\end{figure}

Figure~\ref{fig:finetuning_overlap} shows substantial alignment between the
foundation and fine-tuned canonical subspaces throughout the active part of
the spectrum. Importantly, these finetuned models already exhibit
substantial predictive adaptation: validation loss decreases from \(2.3030\)
to \(0.8157\) on GSM8K and from \(3.9474\) to \(1.7361\) on ELI5, while
token-level accuracy increases from \(68.24\%\) to \(82.15\%\) and from
\(42.89\%\) to \(61.51\%\), respectively
(Appendix~\ref{sec:finetuning_analysis}). Thus, the observed alignment is not
simply a consequence of comparing the foundation model with an essentially
unchanged checkpoint. For Qwen2.5-14B-Instruct, \(99.9\%\) of the foundation model's spectral energy is contained within approximately
\(r\!\approx\!32\mathrm{k}\) modes. At this rank, the fine-tuned models retain
roughly \(0.7\)--\(0.9\) overlap with the foundation-model subspace, compared
with \(r/V\!\approx\!0.21\) for unrelated isotropic subspaces in a vocabulary
of approximately \(152\mathrm{k}\) tokens.


The preservation also extends across tasks. When the foundation-model
canonical geometry is estimated from ELI5 generations, substantial alignment
remains after GSM8K fine-tuning; similarly, a geometry estimated from GSM8K
generations remains strongly aligned after ELI5 fine-tuning. Thus, even when
the downstream task changes, fine-tuning retains a substantial fraction of
the dominant marginal-normalized predictive geometry of the foundation model.

Interestingly, the spectral boundary \(r_{0.999}\), defined solely from the
eigenvalues of the foundation model, also marks a clear transition in the
subspace-overlap curves. Within the active spectral region
(\(r < r_{0.999}\)), overlap rises rapidly as the leading predictive
directions are added. Around \(r_{0.999}\), the curves enter a second regime
in which additional directions yield only gradual changes in overlap. Thus,
the same rank that captures essentially all predictive energy also separates
a strongly preserved canonical subspace from a much weaker spectral tail.  This agreement between the eigenvalue and eigenvector analyses suggests that
\(r_{0.999}\) identifies not only an effective predictive dimension, but also
a natural boundary of the geometrically stable subspace preserved under
fine-tuning.
\vspace{-1em}

\begin{figure}[t]
\centering
\includegraphics[width=0.325\linewidth]{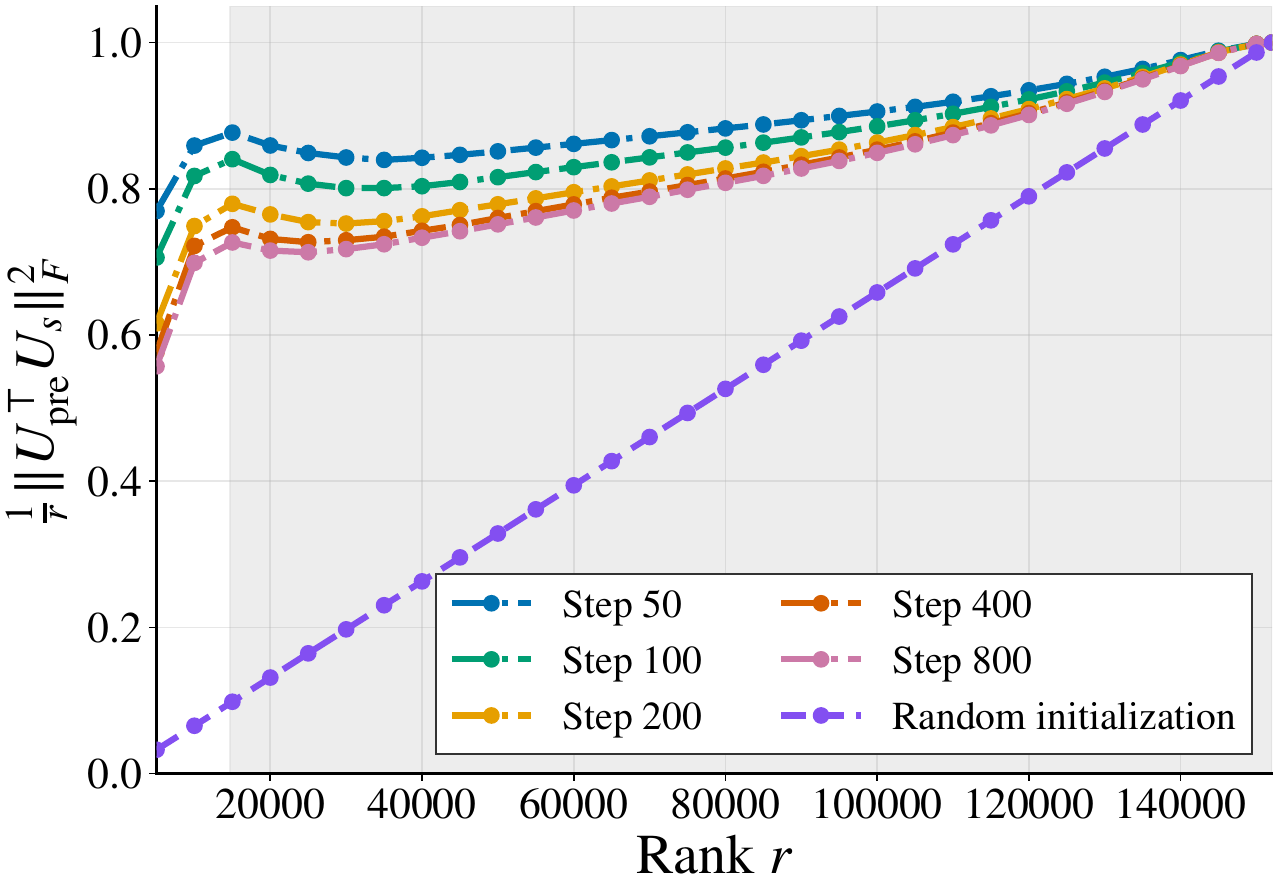}
\includegraphics[width=0.325\linewidth]{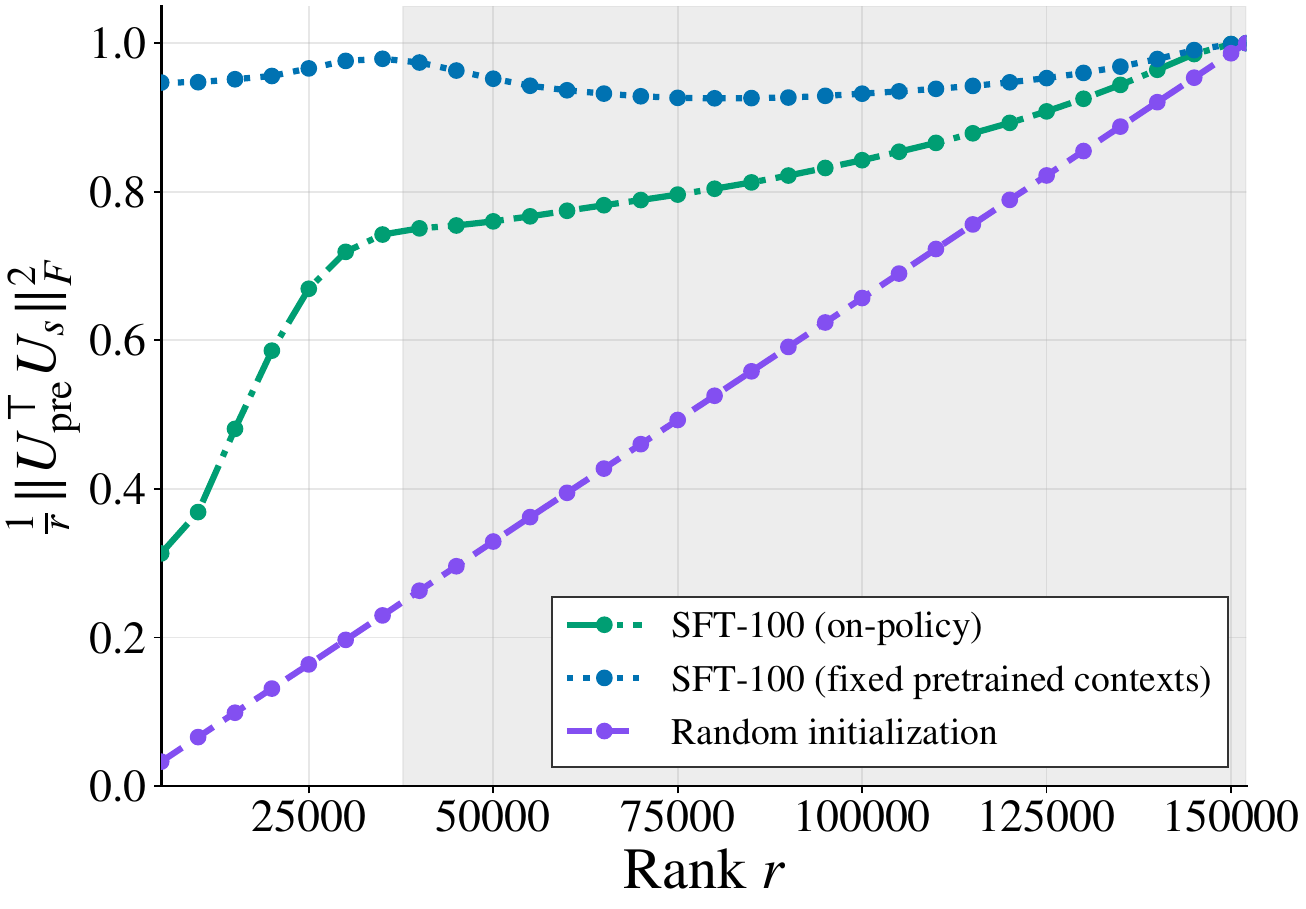}
\includegraphics[width=0.325\linewidth]{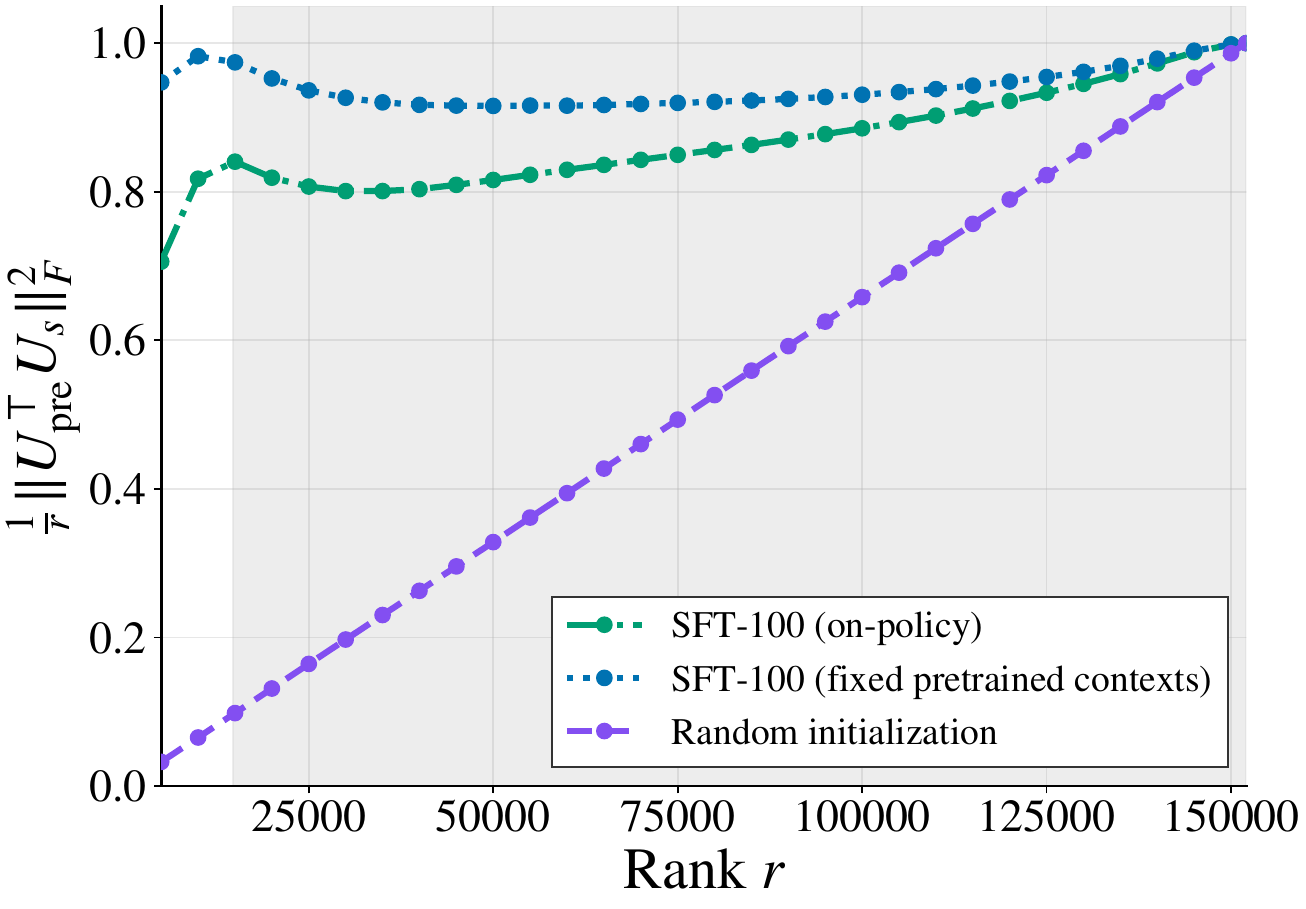}
\caption{
\textbf{Canonical subspace preservation is robust throughout fine-tuning and under a fixed probing distribution.}
\textbf{Left:} Overlap between the LLM canonical subspace and GSM8K fine-tuned checkpoints at steps 50, 100, 200, 400, and 800, showing persistent alignment throughout continued adaptation.
\textbf{Middle--right:} LLM-fine-tuned subspace overlap on ELI5 and GSM8K, respectively, comparing the original on-policy evaluation with a fixed-context control in which both models are evaluated on identical contexts. Preservation remains strong in both settings and is higher under fixed contexts, consistent with part of the on-policy reduction in overlap arising from fine-tuning-induced changes in the visited context distribution rather than from reconstruction of the canonical predictive geometry.
}
\label{fig:fintune_ablation}
\vspace{-1em}
\end{figure}

\paragraph{How does the canonical geometry evolve throughout fine-tuning?}
The preceding analysis compares the foundation model with a single checkpoint
after 100 fine-tuning steps, leaving open whether the observed preservation is
specific to an early stage of adaptation or persists as optimization continues.
We therefore track the canonical geometry throughout the GSM8K fine-tuning
trajectory, re-estimating it at steps 50, 100, 200, 400, and 800. As shown in
Figure~\ref{fig:fintune_ablation} (left), the canonical spectrum remains strongly
concentrated throughout training, while the dominant token-side subspace remains
highly aligned with that of the foundation model even at the latest checkpoints.
This geometric stability occurs despite substantial predictive adaptation: the
negative log-likelihood decreases markedly and token-level accuracy increases
over training (Appendix~\ref{sec:finetuning_analysis},
Figure~\ref{fig:gsm8k_step800_training}). At the task level, GSM8K accuracy
increases from \(84.31\%\) for the foundation model to \(89.61\%\) at step 50
and remains above the pretrained baseline through step 800 (\(85.90\%\)); the
full trajectory is reported in Table~\ref{tab:gsm8k_task_accuracy}. Thus, the strong canonical overlap is not confined to an early fine-tuning
checkpoint: it persists throughout substantially longer optimization, even as
the model's predictive behavior changes. Rather than constructing a new
predictive basis as adaptation proceeds, the model continues to reuse the
dominant canonical subspace established during pretraining, while adjusting
how predictive variation is expressed within that inherited geometry.

\vspace{-1em}

\paragraph{Does preservation persist under a fixed probing distribution?}
Our primary analysis estimates each checkpoint under its own autoregressive
context distribution, because the contexts encountered by an autoregressive LLM
are themselves induced by its previous predictions. This on-policy setup
therefore measures the predictive geometry along the trajectories that each
model actually visits during generation. However, it also means that
fine-tuning changes both the model parameters and the subsequently
contexts, making it difficult to isolate whether the observed geometric
preservation reflects stability of the model itself or similarities between the
induced context distributions. To disentangle these effects, we perform a controlled fixed-context experiment.
For each of GSM8K and ELI5, we first generate a set of contexts using the
foundation model and save these contexts. We then evaluate both the foundation
model and the corresponding task-fine-tuned model on exactly the same contexts.
For each checkpoint, we independently recompute its predictive marginal
\(\hat q_\theta\), construct the marginal-normalized probability deviations,
and estimate the resulting canonical operator under this shared empirical
context distribution. The preservation result remains essentially unchanged. On both datasets, the
canonical spectrum remains strongly concentrated after fine-tuning, and the
dominant fine-tuned canonical subspace remains highly aligned with that of the
foundation model. Thus, the preservation observed in our original on-policy
analysis cannot be attributed to fine-tuning-induced changes in the
autoregressive context distribution. Even when the probing contexts are held
exactly fixed and only the model changes, fine-tuning largely preserves the
dominant canonical predictive geometry.

Taken together, these analyses show that canonical preservation is robust across
three complementary settings: when each model is evaluated along its own
autoregressive trajectories, throughout continued fine-tuning as predictive
behavior changes, and under a controlled comparison in which the probing
contexts are held fixed. Across these settings, fine-tuning preserves two
distinct aspects of the predictive geometry: the low-dimensional concentration
of context-dependent variation and, more strongly, much of the canonical token
subspace carrying that variation. The observed preservation is therefore
neither specific to an early checkpoint nor explained by fine-tuning-induced
changes in the context distribution. Instead, downstream adaptation appears to
modify prediction largely within a canonical geometry inherited from the
foundation model. These findings motivate the \textbf{Canonical Subspace Hypothesis}:
\textit{language-model pretraining organizes next-token prediction around a
low-dimensional canonical token geometry that downstream adaptation largely
reuses rather than reconstructs}.

\vspace{-1em}
\section{Conclusion}
\vspace{-1em}

In this paper, we introduced a spectral framework for characterizing the geometry of LLM
next-token prediction directly in probability space. By separating
context-dependent variation from the model's predictive marginal, the framework
decomposes next-token distributions into orthogonal canonical token modes and
provides complementary measures of their spectral concentration and geometric
orientation. Using this framework, we find that foundation LLMs exhibit a
pronounced low-dimensional predictive geometry: despite operating over
vocabularies with more than \(10^5\) tokens, most context-dependent predictive
variation is concentrated in a restricted set of dominant token-space
directions. Across both model families and multiple context distributions, the
canonical spectrum remains strongly concentrated in this restricted region.

Beyond measuring the effective dimensionality of next-token prediction, our
framework allows us to directly compare the predictive geometry of a foundation
LLM and its fine-tuned variants. We find that fine-tuning changes
\(p_\theta(\cdot\mid h)\) while largely preserving both the concentration of
the canonical spectrum and the dominant token-side canonical subspace, including
under cross-task adaptation. \(r_{0.999}\) also marks a geometric transition. These results motivate the \textbf{Canonical
Subspace Hypothesis}: \textit{language-model pre-training organizes next-token
prediction around a low-dimensional token geometry that downstream adaptation
largely reuses rather than reconstructs}. By making this subspace explicit, our
framework provides a geometric view of efficient LLM adaptation: fine-tuning
can modify the model's conditional next-token distributions and downstream
behavior while retaining much of the predictive basis learned by the foundation
model. The framework is general and applies directly to the next-token distributions
produced by any LLM. Future work can use it, for example, to compare how
different post-training procedures, such as supervised fine-tuning and GRPO,
reshape \(p_\theta(\cdot\mid h)\), or to study geometric scaling laws by
tracking how the canonical spectrum and dominant token-side subspace evolve
with model scale.

 \subsubsection*{Acknowledgments}
The research reported in this publication was supported by funding from King Abdullah University of Science and Technology (KAUST) - Center of Excellence for Generative AI, under award number 5940. For computer time, this research used Ibex managed by the Supercomputing Core Laboratory at King Abdullah University of Science \& Technology (KAUST) in Thuwal, Saudi Arabia. 



\bibliography{iclr2027_conference}
\bibliographystyle{iclr2027_conference}

\newpage

\appendix
\section{Why Probability-Space Geometry Rather Than Logit Rank?}
\label{app:logit_rank}

A natural alternative to our canonical analysis is to study low-rank structure
directly in the model's logits. Here we clarify why the two notions characterize
different geometric objects.

\paragraph{Architectural rank constraint in logit space.}
Let
\(\ell_\theta(h)\in\mathbb{R}^{V}\) denote the vector of pre-softmax logits
produced at context \(h\). For a standard language-model head,
\begin{equation}
\ell_\theta(h)
=
W r_\theta(h)+b,
\label{eq:appendix_logits}
\end{equation}
where \(r_\theta(h)\in\mathbb{R}^{d}\) is the final hidden representation,
\(W\in\mathbb{R}^{V\times d}\), and \(b\in\mathbb{R}^{V}\).
For a collection of \(N\) contexts, let
\[
L_\theta
=
\begin{bmatrix}
\ell_\theta(h_1) &
\cdots &
\ell_\theta(h_N)
\end{bmatrix}
\in\mathbb{R}^{V\times N}.
\]
Then
\begin{equation}
L_\theta
=
W R_\theta
+
b\mathbf{1}^{\top},
\qquad
\operatorname{rank}(L_\theta)
\leq d+1,
\label{eq:logit_rank_bound}
\end{equation}
where
\(R_\theta=[r_\theta(h_1),\ldots,r_\theta(h_N)]\).
Thus, low rank of the ordinary next-token logit matrix is directly constrained
by the architecture through the hidden dimension \(d\), closely related to the
softmax bottleneck \citep{yang2017breaking}.

Our canonical spectrum measures a different object. It is constructed from the
realized conditional probabilities
\begin{equation}
p_\theta(\cdot\mid h)
=
\operatorname{softmax}(\ell_\theta(h))
\label{eq:softmax_map}
\end{equation}
after separating the model's predictive marginal
\(q_\theta=\mathbb{E}_{h\sim\mu}[p_\theta(\cdot\mid h)]\).
The softmax map is nonlinear. Consequently, the architectural rank bound in
~\eqref{eq:logit_rank_bound} does not impose an analogous \(d+1\) bound on
the linear span or covariance of the resulting probability vectors.

Importantly, this does not mean that softmax increases the intrinsic manifold
dimension of the model outputs. The image of a \(d\)-dimensional logit
parameterization remains at most \(d\)-dimensional as a nonlinear manifold.
However, a low-dimensional curved manifold can have a much higher-dimensional
linear span and covariance. Our canonical spectrum characterizes this latter
linear organization of context-dependent probability variation, rather than
the intrinsic dimension of the underlying nonlinear manifold.

\paragraph{Canonical geometry of probability deviations.}
Recall that our analysis uses the marginal-normalized probability deviation
\begin{equation}
z_\theta(h)
=
D_{q_\theta}^{-1/2}
\bigl(
p_\theta(\cdot\mid h)-q_\theta
\bigr),
\label{eq:appendix_whitened_deviation}
\end{equation}
and the corresponding token-side covariance
\begin{equation}
C_\theta
=
\mathbb{E}_{h\sim\mu}
\left[
z_\theta(h)z_\theta(h)^\top
\right].
\label{eq:appendix_canonical_cov}
\end{equation}
For a finite set of contexts, the matrix whose columns are
\(z_\theta(h_i)/\sqrt{N}\) can be written as
\begin{equation}
B_\theta
=
\begin{bmatrix}
\frac{z_\theta(h_1)}{\sqrt{N}} &
\cdots &
\frac{z_\theta(h_N)}{\sqrt{N}}
\end{bmatrix},
\qquad
C_\theta=B_\theta B_\theta^\top.
\label{eq:appendix_B}
\end{equation}
Its entries are
\begin{equation}
B_\theta(x,i)
=
\frac{1}{\sqrt{N}}
\frac{p_\theta(x\mid h_i)-q_\theta(x)}
{\sqrt{q_\theta(x)}}.
\label{eq:appendix_B_entries}
\end{equation}
Thus, the canonical eigenspectrum is determined by fluctuations of the
\emph{normalized probabilities} around their predictive marginal, rather than
by linear dependence among the pre-softmax scores.

Low rank of \(L_\theta\) therefore does not determine the spectral
concentration of \(C_\theta\). Conversely, concentration of the canonical
spectrum does not imply an additional low-rank constraint on the logits.
The two analyses concern different spaces and answer different questions:
logit rank characterizes the linear parameterization of pre-softmax scores,
whereas the canonical spectrum characterizes how the model's realized
probability distributions vary with context.

\paragraph{Relation to log-likelihood-ratio geometry.}
A stronger alternative might be to characterize context dependence in
log-probability space rather than through raw logits. We therefore ask whether
low-dimensional structure in the log-likelihood ratio
\(\log p_\theta(x\mid h)/q_\theta(x)\) would already imply the
low-dimensional canonical geometry studied here.  The distinction can also be expressed through the log-likelihood ratio
\begin{equation}
s_\theta(h,x)
=
\log
\frac{p_\theta(x\mid h)}
{q_\theta(x)}.
\label{eq:appendix_llr}
\end{equation}
A low-dimensional model in natural-parameter space may, for example, take the
form
\begin{equation}
p_\theta(x\mid h)
=
q_\theta(x)
\exp\left(
\sum_{k=1}^{r}
\tau_k f_k(h)g_k(x)
-
A_\theta(h)
\right),
\label{eq:appendix_exp_family}
\end{equation}
where \(A_\theta(h)\) is the context-dependent normalizer. Equivalently,
\begin{equation}
s_\theta(h,x)
=
\sum_{k=1}^{r}
\tau_k f_k(h)g_k(x)
-
A_\theta(h).
\label{eq:appendix_llr_lowrank}
\end{equation}
This describes low-dimensional structure in log-probability, or
natural-parameter, space.

By contrast, the canonical decomposition is linear in the
\emph{relative probability deviation}:
\begin{equation}
\frac{p_\theta(x\mid h)}
{q_\theta(x)}
-1
=
\sum_k
\sigma_k^{(\theta)}
\phi_k^{(\theta)}(h)
\psi_k^{(\theta)}(x).
\label{eq:appendix_relative_deviation}
\end{equation}
The two representations are connected exactly by
\begin{equation}
\frac{p_\theta(x\mid h)}
{q_\theta(x)}
-1
=
\exp\!\left(s_\theta(h,x)\right)-1.
\label{eq:appendix_exp_relation}
\end{equation}
Indeed, even a rank-one log-likelihood ratio
\(s(h,x)=f(h)g(x)\) generates the sequence of components
\(f(h)^m g(x)^m\) through the expansion of \(e^{s}-1\), and can therefore
produce much higher rank in probability space. Because elementwise exponentiation is nonlinear, it does not preserve matrix
rank or singular directions. Hence, low-rank structure in
\(s_\theta(h,x)\) does not in general imply the same low-rank structure in the
relative probability deviations appearing in ~\eqref{eq:appendix_relative_deviation}.

The two quantities agree locally. When
\(|s_\theta(h,x)|\) is small,
\begin{equation}
\exp(s_\theta(h,x))-1
=
s_\theta(h,x)
+
O\!\left(s_\theta(h,x)^2\right).
\label{eq:appendix_local_relation}
\end{equation}
Thus, in the weak-dependence regime, the relative probability deviation and
the log-likelihood ratio agree to first order. Away from this regime, however,
their geometries need not coincide.

\paragraph{What the canonical spectrum measures.}
These distinctions clarify the object studied in this work. The canonical
geometry is invariant to context-dependent additive shifts of the logits,
since such shifts leave \(p_\theta(\cdot\mid h)\) unchanged. It also separates
the context-independent predictive marginal \(q_\theta\) from the ways in
which context redistributes probability across tokens. Moreover, unlike the
architectural rank bound on logits, the canonical spectrum admits the exact
dependence interpretation
\begin{equation}
\sum_k \lambda_k^{(\theta)}
=
\chi^2
\!\left(
P_\theta(H,X)
\,\middle\|\,
\mu(H)q_\theta(X)
\right),
\label{eq:appendix_chi2_recap}
\end{equation}
established in Lemma~1.

Therefore, the low-dimensional phenomenon studied in this paper is not the
statement that LLM logits are low rank. Rather, it is the empirical finding
that the \emph{context-dependent variation of the realized next-token
probabilities}, after accounting for the predictive marginal, is concentrated
in a restricted set of canonical token directions. Recent analyses of
low-dimensional structure in sequential log-probabilities study a
complementary logit- or natural-parameter-space phenomenon
\citep{golowich2026sequences}; our focus is specifically the geometry of the
next-token predictive distribution itself.

\newpage

\section{Random vs Pretrained Analysis} \label{random_pretrained_appendix}

\begin{figure}[h]
\centering
\includegraphics[width=0.49\linewidth]{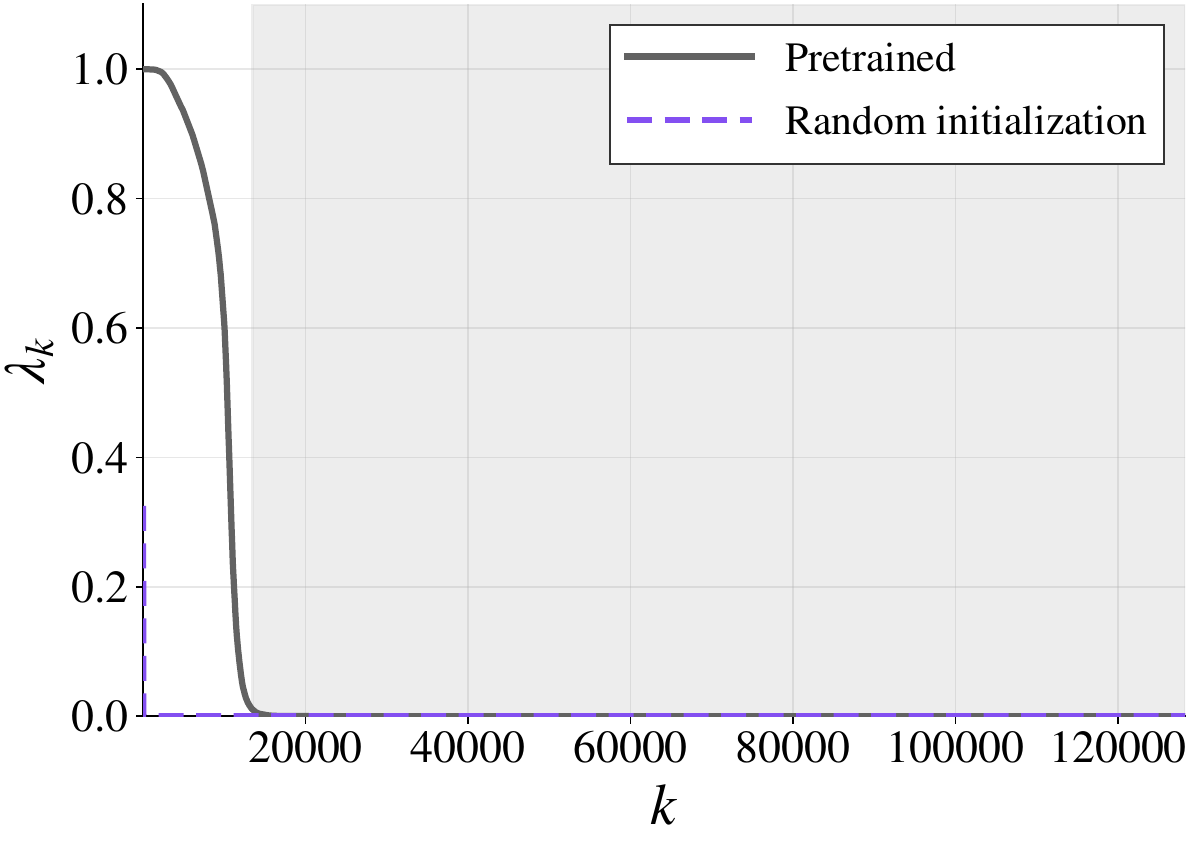}
\includegraphics[width=0.49\linewidth]{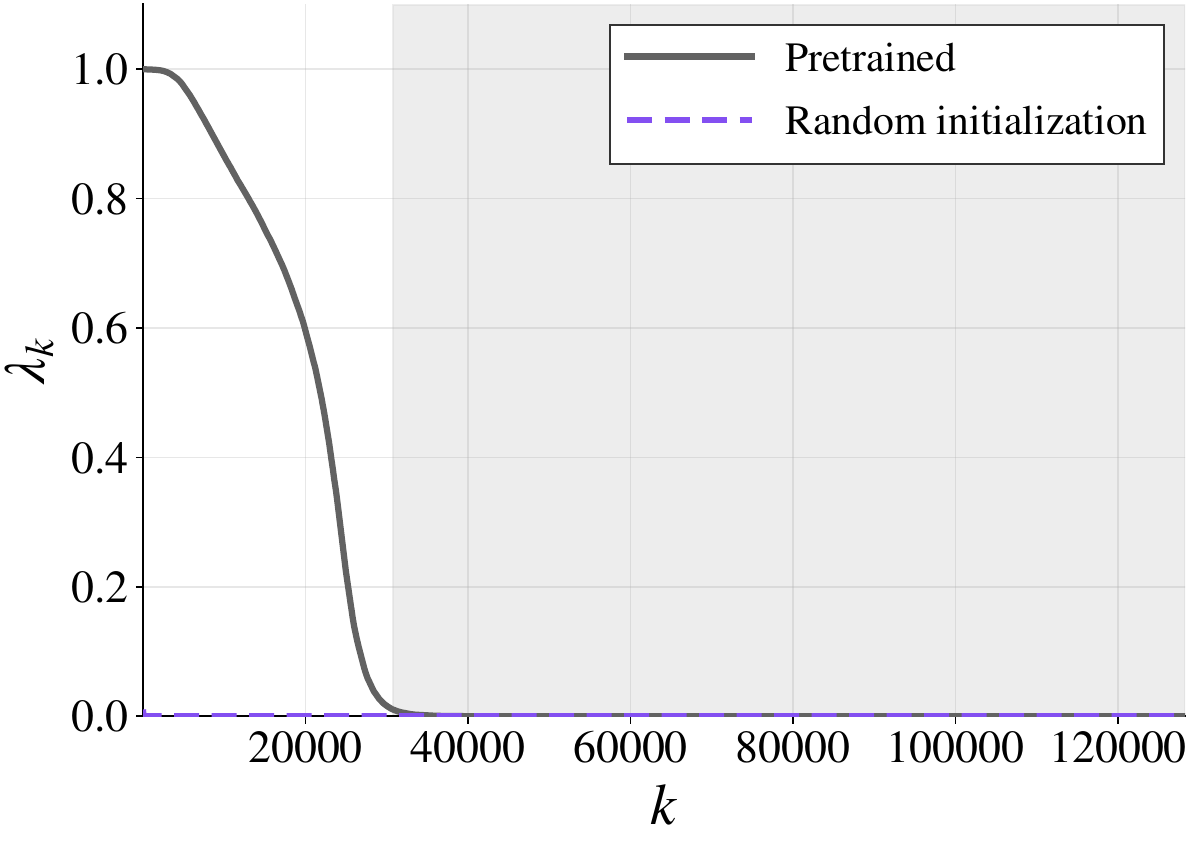}
\includegraphics[width=0.49\linewidth]{Figures_ICLR27/qwen25_14b_gsm8k_pretrained_vs_random_large_font_full_final.pdf}
\includegraphics[width=0.49\linewidth]{Figures_ICLR27/qwen25_14b_mmlu_pretrained_vs_random_large_font_full_final.pdf}
\caption{\textbf{Training induces a structured predictive spectrum.}
Ordered canonical eigenvalues for Meta-Llama-3.1-8B-Instruct (up) and
Qwen2.5-14B-Instruct (down) on GSM8K (left) and MMLU. Solid curves denote foundation models
and dashed curves randomly initialized models with the same architecture.
Random initialization produces an almost degenerate spectrum, whereas trained
models develop a broad set of active canonical modes while remaining strongly
concentrated relative to the full vocabulary dimension. The shaded region
denotes the spectral tail beyond the rank containing \(99.9\%\) of the
foundation model's cumulative spectral energy.}
\label{fig:pretrained_vs_random_appendix}
\end{figure}

\section{Analysis of Different Thresholds for Effective Canonical Dimension} \label{threshold_dimension}

\begin{table}[h]
\centering
\caption{\textbf{Effective canonical dimension at different spectral energy thresholds.}
For each model and dataset, \(r_{\alpha}\) denotes the smallest number of canonical modes required to capture an \(\alpha\) fraction of the total spectral energy. Percentages indicate the fraction of the vocabulary dimension \(V\).}

\label{tab:effective_rank_thresholds}
\hspace*{-3em}
\begin{tabular}{llrrrrr}
\toprule
Model & Dataset & \(V\) & \(r_{0.80}\) & \(r_{0.90}\) & \(r_{0.95}\) & \(r_{0.99}\) \\
\midrule
Llama-3.1-8B & GSM8K
& 128,256
& 8,212 (6.40\%)
& 9,495 (7.40\%)
& 10,270 (8.01\%)
& 11,553 (9.01\%) \\

Llama-3.1-8B & MMLU
& 128,256
& 17,942 (13.99\%)
& 21,160 (16.50\%)
& 23,240 (18.12\%)
& 26,536 (20.69\%) \\

Qwen2.5-14B & GSM8K
& 152,064
& 8,830 (5.81\%)
& 10,245 (6.74\%)
& 11,158 (7.34\%)
& 12,636 (8.31\%) \\

Qwen2.5-14B & MMLU
& 152,064
& 18,027 (11.85\%)
& 21,565 (14.18\%)
& 23,960 (15.76\%)
& 27,631 (18.17\%) \\
\bottomrule
\end{tabular}
\end{table}

\newpage
{
\section{Fine-tuning Analysis}
\label{sec:finetuning_analysis}

This appendix provides additional optimization and task-performance results for
the fine-tuned checkpoints analyzed in Subsection~\ref{sec:finetuning_geometry}. These
results serve two purposes. First, they verify that the step-100 checkpoints
used in the main canonical-geometry analysis undergo substantial predictive
adaptation relative to the foundation model. Second, they characterize the
longer GSM8K fine-tuning trajectory used to study whether canonical-subspace
preservation persists as optimization continues.

\subsection{Adaptation at the Step-100 Checkpoints}
\label{app:step100_adaptation}

Figure~\ref{fig:step100_training_curves} shows the training and validation
dynamics for the GSM8K and ELI5 fine-tuning runs used in the main-text
fine-tuning analysis. In both cases, supervised fine-tuning produces substantial
changes in predictive performance by step 100.

\begin{figure}[h]
    \centering
    \includegraphics[width=1.0\linewidth]
    {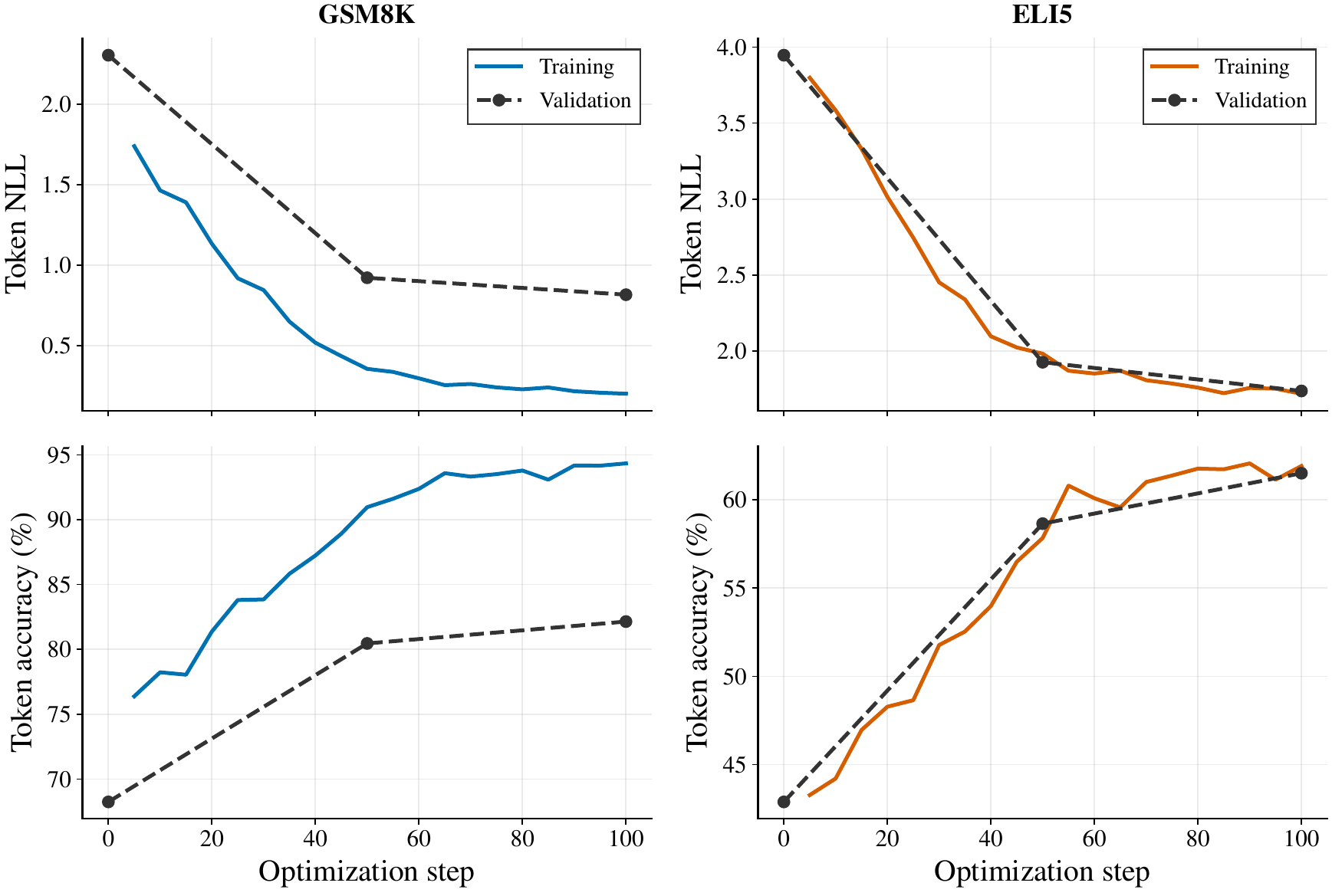}
    \caption{
    Training and validation dynamics for Qwen2.5-14B-Instruct fine-tuned on
    GSM8K and ELI5. These step-100 checkpoints are the models used in the
    canonical-spectrum and subspace analyses in
    Figure~\ref{fig:finetuning_overlap}.}
    \label{fig:step100_training_curves}
\end{figure}

Table~\ref{tab:step100_validation} quantifies the corresponding validation
changes. On GSM8K, validation loss decreases from \(2.3030\) to \(0.8157\),
perplexity decreases from \(10.00\) to \(2.26\), and token-level accuracy
increases from \(68.24\%\) to \(82.15\%\). On ELI5, validation loss decreases
from \(3.9474\) to \(1.7361\), perplexity decreases from \(51.80\) to \(5.68\),
and token-level accuracy increases from \(42.89\%\) to \(61.51\%\). Thus, the
high canonical-subspace overlap reported in the main text is not a consequence
of comparing the foundation model with an essentially unchanged checkpoint.

\begin{table}[h]
    \centering
    \caption{
    Validation performance before and after 100 steps of supervised fine-tuning.
    Token accuracy denotes next-token prediction accuracy under teacher-forced
    evaluation and should not be confused with task-level GSM8K answer
    accuracy reported in Table~\ref{tab:gsm8k_task_accuracy}.}
    \label{tab:step100_validation}
    \begin{tabular}{llccc}
        \toprule
        Dataset & Model & Validation loss & Perplexity & Token accuracy \\
        \midrule
        GSM8K & Pretrained & 2.3030 & 10.00 & 68.24\% \\
        GSM8K & SFT-100    & \textbf{0.8157} & \textbf{2.26} & \textbf{82.15\%} \\
        \midrule
        ELI5 & Pretrained & 3.9474 & 51.80 & 42.89\% \\
        ELI5 & SFT-100    & \textbf{1.7361} & \textbf{5.68} & \textbf{61.51\%} \\
        \bottomrule
    \end{tabular}
\end{table}

For completeness, the corresponding training metrics at step 100 are reported
in Table~\ref{tab:step100_training}. The GSM8K checkpoint has processed
\(375{,}756\) training tokens and reaches a training loss of \(0.2008\) with
\(94.34\%\) token accuracy. The ELI5 checkpoint has processed \(256{,}049\)
tokens and reaches a training loss of \(1.7179\) with \(61.92\%\) token
accuracy.

\begin{table}[h]
    \centering
    \caption{
    Training statistics at the step-100 checkpoints used in the main
    fine-tuning analysis.}
    \label{tab:step100_training}
    \begin{tabular}{lccc}
        \toprule
        Dataset & Tokens seen & Training loss & Training token accuracy \\
        \midrule
        GSM8K & 375,756 & 0.2008 & 94.34\% \\
        ELI5  & 256,049 & 1.7179 & 61.92\% \\
        \bottomrule
    \end{tabular}
\end{table}

\subsection{Fine-tuning Dynamics Beyond Step 100}
\label{app:long_finetuning}

To test whether canonical-geometry preservation is specific to an early
fine-tuning checkpoint, we extend the GSM8K run to 800 optimization steps and
analyze checkpoints at steps 50, 100, 200, 400, and 800. The corresponding
optimization dynamics are shown in Figure~\ref{fig:gsm8k_step800_training}.

\begin{figure}[h]
    \centering
    \includegraphics[width=0.5\linewidth]
    {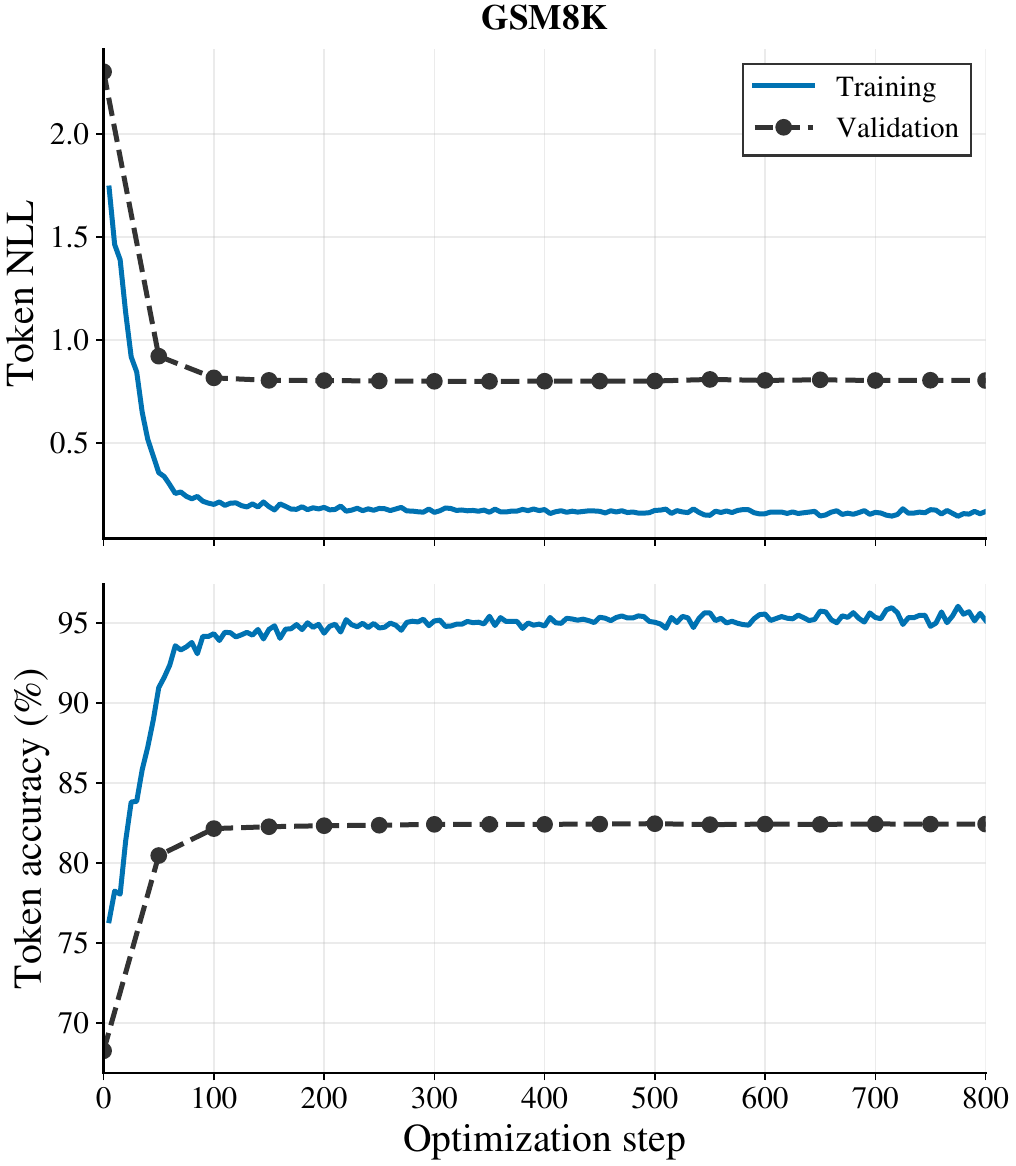}
    \caption{
    Training and validation dynamics for Qwen2.5-14B-Instruct fine-tuned on
    GSM8K for 800 optimization steps. These checkpoints are used in the
    fine-tuning dynamics analysis in Figure~\ref{fig:fintune_ablation}.} \label{fig:gsm8k_step800_training}
\end{figure}

The task-level GSM8K accuracy across this trajectory is reported in
Table~\ref{tab:gsm8k_task_accuracy}. The foundation model starts at
\(84.31\%\). Accuracy increases to \(89.61\%\) at step 50 and remains above the
foundation-model accuracy at all evaluated checkpoints through step 800.
Importantly, these task-level changes occur while the canonical spectrum remains
low-dimensional and the dominant canonical subspace remains strongly aligned
with that of the foundation model, as shown in
Figure~\ref{fig:fintune_ablation}. This provides evidence that geometric
preservation persists throughout continued optimization rather than being an
artifact of selecting the step-100 checkpoint.

\begin{table}[h]
    \centering
    \caption{
    GSM8K task-level answer accuracy across the extended supervised
    fine-tuning trajectory. This metric evaluates final answer correctness and
    is distinct from the token-level accuracy reported in the optimization
    curves and Table~\ref{tab:step100_validation}.}
    \label{tab:gsm8k_task_accuracy}
    \begin{tabular}{lcc}
        \toprule
        Checkpoint & Correct & Task accuracy \\
        \midrule
        Pretrained & 1,112 & 84.31\% \\
        Step 50    & 1,182 & \textbf{89.61\%} \\
        Step 100   & 1,160 & 87.95\% \\
        Step 200   & 1,140 & 86.43\% \\
        Step 400   & 1,132 & 85.82\% \\
        Step 800   & 1,133 & 85.90\% \\
        \bottomrule
    \end{tabular}
\end{table}

The task-performance trajectory is non-monotonic: the largest improvement is
observed early in fine-tuning, followed by a gradual reduction while remaining
above the pretrained baseline through step 800. This makes the geometric result
particularly informative. Canonical-subspace preservation is observed across
checkpoints with meaningfully different task performance and throughout a
substantially longer optimization trajectory, rather than only for a single
weakly adapted model. Figure~\ref{fig:eigenvalues_800steps} shows that the
spectral structure is similarly stable throughout this trajectory. All
fine-tuned checkpoints retain the same strongly concentrated spectrum as the
foundation model, with no expansion of predictive variation toward higher-rank
modes. If anything, the spectra exhibit a slight tendency to decay slightly earlier as
fine-tuning progresses.  With the persistent subspace alignment reported
in Figure~\ref{fig:fintune_ablation}, this indicates that continued supervised
adaptation does not construct a new high-dimensional predictive geometry.
Instead, it largely reuses the dominant canonical structure established during
pretraining, while modestly redistributing and concentrating predictive
variation within that structure.

\begin{figure}[h]
    \centering
    \includegraphics[width=0.5\linewidth]
    {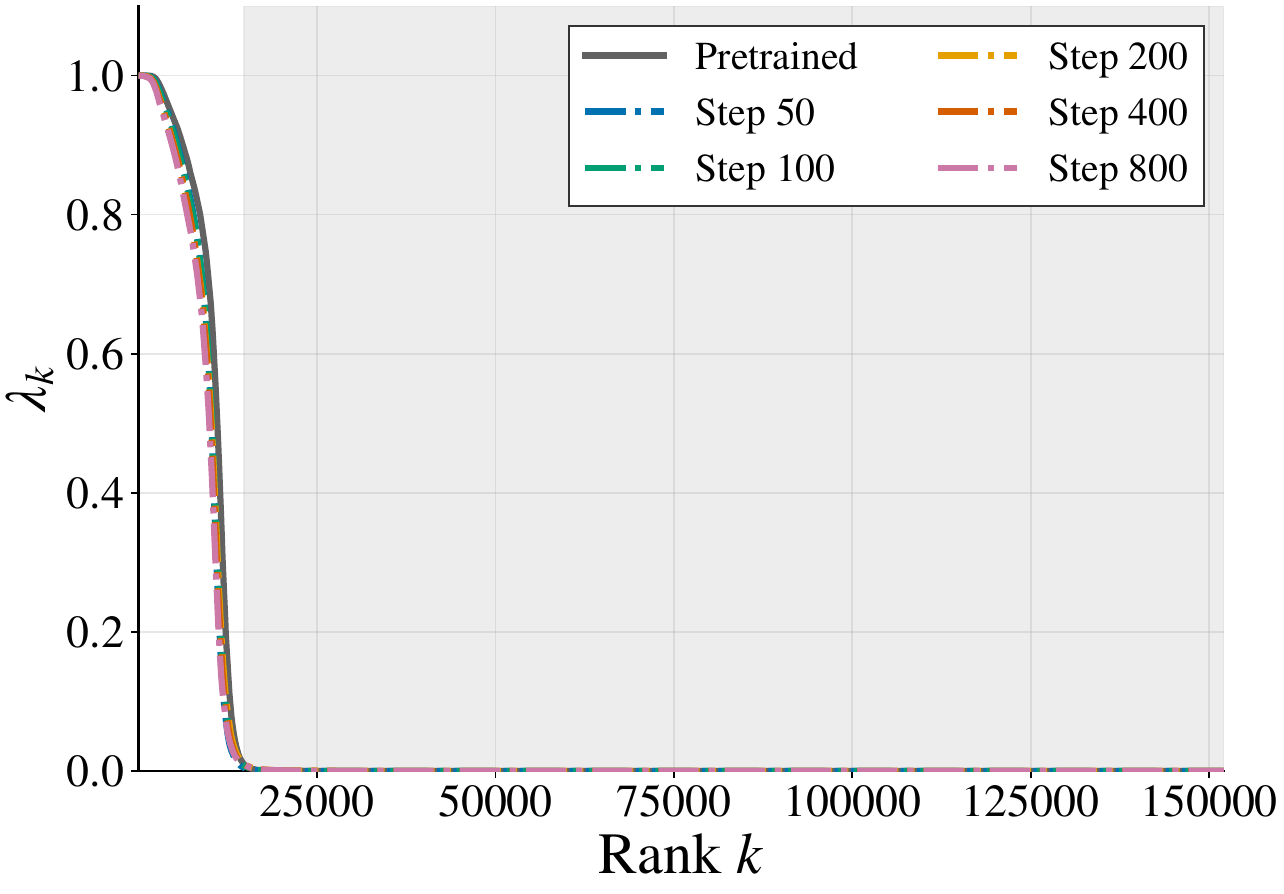}
    \caption{
    Evolution of the canonical eigenvalue spectrum throughout GSM8K
    fine-tuning. We show the foundation model and checkpoints at steps
    50, 100, 200, 400, and 800. The spectra remain strongly concentrated
    throughout optimization and closely follow the foundation-model spectrum.
    Later checkpoints exhibit a slight earlier decay, indicating that continued
    fine-tuning does not introduce substantial predictive variation in new
    higher-rank directions and, if anything, further concentrates the existing
    canonical spectrum.}
    \label{fig:eigenvalues_800steps}
\end{figure}

\subsection{Fixed-Context Control}
\label{app:fixed_context}

Our main fine-tuning analysis estimates each checkpoint under its own
autoregressive context distribution. This on-policy construction reflects the
contexts that each model actually visits during generation, but it also allows
fine-tuning to change both the model and the probing context distribution. To
separate these effects, we additionally perform a fixed-context control for
GSM8K and ELI5.

For each dataset, we generate the probing contexts once using the foundation
model and save them. We then evaluate the foundation model and the
corresponding task-fine-tuned model on exactly the same saved contexts. Each
checkpoint retains its own predictive marginal
\[
\hat q_\theta(x)
=
\frac{1}{N}\sum_{i=1}^{N}p_\theta(x\mid h_i),
\]
computed over this shared empirical context distribution, and we recompute its
canonical operator and eigendecomposition accordingly. Thus the context
distribution is held fixed while the model parameters, and consequently the
model-induced predictive marginal, are allowed to change.

The fixed-context analysis reproduces the qualitative behavior observed in the
main on-policy experiment: the canonical spectra remain strongly concentrated,
and the dominant canonical subspaces of the fine-tuned models remain highly
aligned with those of the foundation model. Full fixed-context
subspace-overlap results are reported in
Figures\ref{fig:fintune_ablation} (middle–right).
This confirms that the preservation observed in the main analysis is not driven
by fine-tuning-induced differences in the autoregressive trajectories used to
probe the models.

}

\section{Predictive Marginal Analysis}
\label{app:predictive_marginal}

Our canonical geometry is defined jointly by the model \(p_\theta\) and the
probing context distribution \(\mu\). We therefore do not expect the resulting
geometry to be independent of dataset statistics. Indeed, the main results
already show that different probing distributions, such as GSM8K and MMLU,
induce different effective canonical dimensions. Here we clarify the distinct
role of the model's predictive marginal and examine whether the observed
spectral concentration can be interpreted simply as a consequence of token
frequency.

For a collection of contexts \(\{h_i\}_{i=1}^N\), the predictive marginal is
estimated as
\[
\hat q_\theta(v)
=
\frac{1}{N}
\sum_{i=1}^{N}
p_\theta(v\mid h_i).
\]
Importantly, \(\hat q_\theta\) is an average of the model's complete
next-token probability vectors, rather than a histogram of sampled next-token
IDs. Each of our approximately \(10^6\) contexts therefore contributes a
probability value for every vocabulary coordinate. For Qwen2.5-14B-Instruct,
each of the \(152{,}064\) vocabulary coordinates is consequently evaluated
approximately \(10^6\) times, including tokens that are never selected by the
decoder.

The predictive marginal and the canonical spectrum describe different
quantities. The former describes where probability mass lies on average,
whereas the canonical operator is constructed from context-dependent deviations
around this marginal,
\[
z_\theta(h)
=
D_{q_\theta}^{-1/2}
\left(
p_\theta(\cdot\mid h)-q_\theta
\right),
\qquad
C_\theta
=
\mathbb{E}_{h\sim\mu}
\left[
z_\theta(h)z_\theta(h)^\top
\right].
\]
Consequently, the distribution of marginal token probabilities does not by
itself determine the canonical eigenspectrum. For example, if
\(p_\theta(\cdot\mid h)=q_\theta\) for every context, then \(C_\theta=0\)
regardless of how concentrated or non-uniform \(q_\theta\) may be.

\begin{figure}[t]
    \centering
    \includegraphics[width=0.9\linewidth]
    {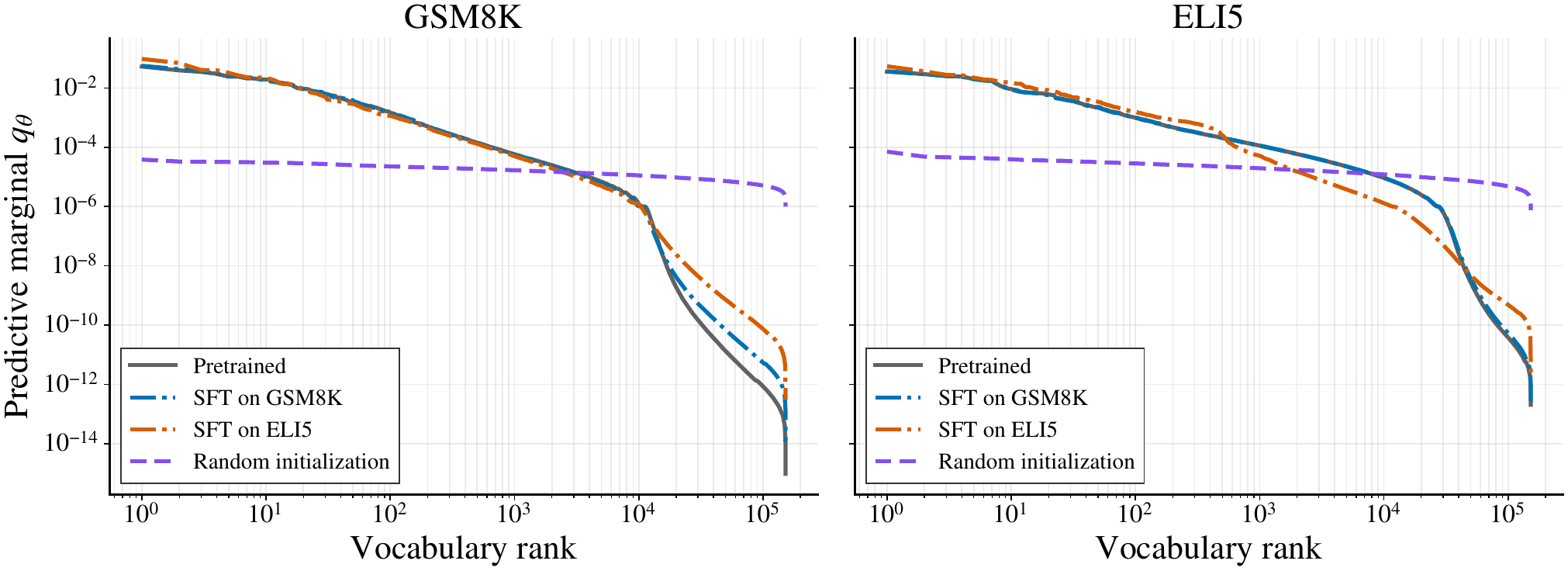}
    \caption{ 
    Ranked predictive marginal \(\hat q_\theta(v)\) for
    Qwen2.5-14B-Instruct under GSM8K (left) and ELI5 (right) probing
    distributions. Curves show the foundation model, models fine-tuned on
    GSM8K and ELI5, and random initialization. The predictive marginal is
    strongly model- and dataset-dependent and exhibits behavior qualitatively
    distinct from the canonical eigenspectrum.}
    \label{fig:ranked_predictive_marginal}
\end{figure}

Figure~\ref{fig:ranked_predictive_marginal} visualizes the ranked predictive
marginal for Qwen2.5-14B-Instruct on GSM8K and ELI5 contexts, before and after
fine-tuning, together with random initialization.

The ranked marginals vary substantially with both the probing distribution and
fine-tuning. For the foundation model, \(99.9\%\) of marginal probability mass
is contained within \(11{,}544\) tokens on GSM8K contexts, compared with
\(32{,}503\) tokens on ELI5 contexts. Thus, ELI5 does not correspond to a
smaller effective predictive vocabulary than GSM8K. Fine-tuning also changes
the marginal in a task-dependent manner. On ELI5 contexts, for example, ELI5
fine-tuning reduces the number of tokens required to capture \(99.9\%\) of
marginal mass from \(32{,}503\) to \(23{,}514\).

Most importantly, marginal concentration and canonical dimensionality do not
track one another in a direct way. Random initialization produces a much
broader predictive marginal: approximately \(151\mathrm{k}\) of the
\(152{,}064\) vocabulary tokens are required to capture \(99.9\%\) of its
marginal mass. Nevertheless, as shown in the canonical-spectrum analysis,
the corresponding random model has an almost degenerate canonical spectrum.
Conversely, pretraining creates substantial context-dependent predictive
variation across many canonical modes while the marginal itself becomes much
more structured.

This comparison clarifies the interpretation of our results. We do not claim
that the canonical geometry is independent of the probing data or of token
statistics. Rather, \(q_\theta\) forms part of the definition of the geometry.
The canonical spectrum characterizes the additional structure of how the
model's full next-token distribution changes around this marginal as context
varies. Thus, the low-dimensional canonical structure studied in this work
should not be interpreted as a histogrammatic consequence of observing only a
small number of vocabulary items.

Although the predictive marginal does not determine the canonical spectrum, we do not claim that language-frequency statistics are irrelevant to its concentration. Rare tokens may exhibit smaller context-dependent probability variation under a given probing distribution, and this can contribute to the effective dimensionality we observe. Our results instead show that marginal-frequency concentration alone is insufficient to explain the canonical spectral behavior.

\end{document}